\documentclass[a4paper]{article}

\usepackage{graphicx}
\usepackage{xcolor}

\usepackage{textcomp} % Text Companion fonts
\usepackage{amsmath} \allowdisplaybreaks
\usepackage{amssymb}
\usepackage{amsfonts}
\usepackage{amsbsy}
\usepackage{bbold}
\usepackage{latexsym}
\usepackage{stmaryrd}
\usepackage{amsthm}
\theoremstyle{remark}
\newtheorem{example}{Example}

\usepackage{mathtools}

\usepackage{hyperref}
\usepackage{cleveref} % enhances LATEX’s cross-referencing features
\crefformat{footnote}{#2\footnotemark[#1]#3}

\usepackage[prependcaption,colorinlistoftodos,textwidth=14mm]{todonotes} 
\newcommand{\florent}[1]{\todo[noline,size=\tiny,color=yellow!40,caption=F]{#1}}
\renewcommand{\florent}[1]{} % uncomment for removing marginal notes
\usepackage{pgf,pgfarrows,pgfnodes, pgfautomata}
\usepackage{tikz}
\usetikzlibrary[snakes]
\usetikzlibrary{backgrounds}
\usetikzlibrary{trees}
\usetikzlibrary {graphs}
\usetikzlibrary{arrows.meta}
\usetikzlibrary{automata}
\usetikzlibrary{positioning}
\usetikzlibrary{shapes.geometric}

\usepackage[xcolor,leftbars]{changebar}
{\begin{quote}%
  \begin{changebar}\cbcolor{gray}\color{black}}%
  {\end{changebar}%
\end{quote}}

\usepackage{musicography}

\usepackage{xspace}

\def\endex{\hspace*{\fill} $\Diamond$\smallskip }

\def\<#1>{\langle #1 \rangle}

\newcommand{\tuplet}[2]{\left[ #2 \right]_{#1}}

\makeatletter
\newsavebox{\@brx}
\newcommand{\llangle}[1][]{\savebox{\@brx}{\(\m@th{#1\langle}\)}%
  \mathopen{\copy\@brx\kern-0.5\wd\@brx\usebox{\@brx}}}
\newcommand{\rrangle}[1][]{\savebox{\@brx}{\(\m@th{#1\rangle}\)}%
  \mathclose{\copy\@brx\kern-0.5\wd\@brx\usebox{\@brx}}}
\makeatother

\makeatletter
\newcommand\footnoteref[1]{\protected@xdef\@thefnmark{\ref{#1}}\@footnotemark}
\makeatother

\makeatletter
\newcommand{\bigplus}{%
  \DOTSB\mathop{\mathpalette\mattos@bigplus\relax}\slimits@
}
\newcommand\mattos@bigplus[2]{%
  \vcenter{\hbox{%
    \sbox\z@{$#1\sum$}%
    \resizebox{!}{0.9\dimexpr\ht\z@+\dp\z@}{\raisebox{\depth}{$\m@th#1+$}}%
  }}%
  \vphantom{\sum}%
}

\def\ie{i.e.\xspace}
\def\eg{e.g.\xspace}

\def\etc{etc\xspace}

\def\Bar{\mathsf{bar}}
\def\dBar{\mathsf{end}}
\def\Fork{\mathsf{fork}}

\def\Div{\mathsf{div}}
\def\div{\mathsf{d}}
\def\Tuplet{\Div}
\def\iDeco{\mathsf{ideco}} % \Deco^{-1} 
\def\Deco{\mathsf{deco}}
\def\Orn{\mathsf{orn}}
\def\Chord{\mathsf{chord}}

\def\Note{\mathsf{note}}
\def\note{\mathsf{n}}
\def\Rest{\mathsf{rest}}
\def\rest{\mathsf{r}}
\def\Tie{\mathsf{tie}}
\def\tie{\ensuremath{-}}
\newcommand{\sublist}[3]{{#1}|_{#2}^{#3}}

\newcommand{\Semiring}{\mathbb{S}}

\newcommand{\mini}{\mathit{min}}

\newcommand{\weight}{\mathit{weight}}

\newcommand{\Alphabet}{\ensuremath{\Delta}}

\newcommand{\E}{\ensuremath{\mathcal{E}}}

\newcommand{\G}{\mathcal{G}}
\newcommand{\graph}{\ensuremath{g}}
\newcommand{\tsmdag}{\ensuremath{d}}

\newcommand{\NT}{\ensuremath{\mathcal{N}}}
\newcommand{\Prod}{\ensuremath{\mathcal{P}}}
\newcommand{\V}{\ensuremath{\mathcal{V}}}

\newcommand{\src}{\ensuremath{\mathit{source}}}
\newcommand{\target}{\ensuremath{\mathit{target}}}
\newcommand{\incoming}{\ensuremath{\mathit{in}}}
\newcommand{\outgoing}{\ensuremath{\mathit{out}}}
\newcommand{\dincoming}{\ensuremath{\mathit{descin}}}
\newcommand{\interval}{\ensuremath{\mathit{interval}}}

\newcommand{\inarity}{\ensuremath{\mathit{in}}}
\newcommand{\outarity}{\ensuremath{\mathit{out}}}
\newcommand{\lab}{\ensuremath{\mathit{label}}}
\newcommand{\descendants}{\ensuremath{\mathit{desc}}}
\newcommand{\sdescendants}{\ensuremath{\mathit{sdesc}}}
\newcommand{\pending}{\ensuremath{\mathit{pendings}}}
\newcommand{\start}{\ensuremath{\mathit{start}}}
\newcommand{\dur}{\ensuremath{\mathit{dur}}}
\newcommand{\START}{\ensuremath{\mathsf{\scriptstyle START}}}
\newcommand{\CONT}{\ensuremath{\mathsf{\scriptstyle CONT}}}
\newcommand{\STOP}{\ensuremath{\mathsf{\scriptstyle STOP}}}

\def\DO{{\scriptstyle\mathsf{C}}}
\def\RE{{\scriptstyle\mathsf{D}}}
\def\MI{{\scriptstyle\mathsf{E}}}
\def\FA{{\scriptstyle\mathsf{F}}}
\def\SOL{{\scriptstyle\mathsf{G}}}
\def\LA{{\scriptstyle\mathsf{A}}}
\def\SI{{\scriptstyle\mathsf{B}}}

\begin{document}

\title{Tree Score Model}
\author{Florent Jacquemard\\Inria Paris, France\\\nolinkurl{florent.jacquemard@inria.fr}}
\date{}
\maketitle
\sloppy % please retain sloppy command for improved formatting
\begin{abstract}
Tree structures provide a natural representation of music notation, particularly regarding rhythmic aspects, as they capture hierarchical organization and relationship with metre. 
In this paper, we propose a representation based on Directed Acyclic Graphs (trees with shared nodes) that encodes all temporal information exclusively within the graph structure, while node labels, drawn from a finite alphabet, carry only non-temporal attributes. 
Based on this clear separation between types of content, we propose the application to such structures of theoretical tools from the domains of tree and graph rewriting rewriting, formal languages, and tree metrics. 
Finally, we briefly illustrate how this model serves as an Intermediate Representation for addressing challenging problems in music score comparison and automatic music transcription.
\end{abstract}

\section*{Introduction}

% !TEX root = TSM.tex
% music and time representations
There are many different representations of music when it comes to music information processing~\cite{Muller15FMP}.
% It is well known 
Although this topic may have been studied less extensively, 
there are also many different representations of temporal information in music.

\paragraph{Numerical representations.} % Digital
In signal representations of music such as waveforms or spectrograms, 
time points and durations values are drawn from a continuous domain, % (the X-axis), 
and expressed in the unit of seconds.
This is also the case in MIDI files and their equivalent form known as the \emph{piano-roll}.
Although MIDI is sometimes referred to as a “symbolic” representation in the literature,
the time domain is the same for this discrete representation of musical data 
as it is for continuous signal representations.
The same is true for geometric abstract \emph{geometrical} representations of music 
as sets of points in dimension 2, whose coordinates represent the onset and pitch value musical notes,
%without duration,
designed to enable the efficient applications of geometric algorithms to various problems 
in Music Information Retrieval~\cite{Meredith26geometric,Lascabettes26MM}.
%In these settings, 
%
In the case of discrete representations such as piano-roll or point sets,  
an important distinction is often made 
between quantised and unquantised time values, which, to put it simply,  
can be associated with written music in the former case and with performed music in the latter.

\paragraph{Symbolic representations.}
In written music, 
and more specifically in music scores that use 
Common Western musical notation (CWMN), 
durations are represented by symbols. % note values
Each symbol is associated with a \emph{note value} expressed as a fraction of beat 
\florent{fraction of whole note}
(the time unit commonly used in musical notation).
Using a constant tempo value or a tempo curve, 
\florent{formally: tempo + TS + tuplets}
these values can be converted to seconds (or vice versa).
The set of durations that can be written in a music score %is the base 
corresponds to %defines 
the so called \emph{quantised} durations mentioned above, 
forming a restricted subset of the general set of (\emph{unquantised}) real durations. 

There exists many formats %encodings 
for storing written music digitally. 
Text based formats such as ABC~\cite{Walshaw2011abc} or {**kern} % \texttt{**kern}
from the Humdrum toolkit~\cite{Huron2002humdrum} 
can be conveniently edited or read by humans and processed in computational musicology studies, 
but are also incomplete in the sense that they cannot capture all aspects of a music score.
More complete examples are
LilyPond~\cite{Nienhuys2003lilypond} known for the high quality of its musical engravings,
and Guido Music Notation (GMN)~\cite{Hoos1999guido,Daudin2009guidolib}, 
which provides both good human readability and real-time rendering.
In all the above formats, durations are expressed as symbolic CWMN note values.
The XML schemas % encodings 
MusicXML~\cite{MusicXML} %\cite{Good2006musicxml} 
and MEI~\cite{MEI}
are rich machine-readable formats for exchange of digital music scores between communities and applications.
In these encodings, the durations are expressed both as CWMN symbolic note values and as 
numerical values (numbers of beats), which can lead sometimes to inconsistencies~\cite{Leo25tenor}.
Such redundancies, 
the mixing of information from the logical and graphical domains,
as well as a high level of verbosity, make it difficult to process documents directly in these encodings 
for the purposes of information retrieval or analysis. 
%\eg lack of efficient diff tool

Toolkits designed for computational musicology, such as Music21~\cite{Cuthbert10music21} or Partitura~\cite{Partitura22mec}, 
aim to address the challenges associated with processing XML-formatted score files by providing in-memory Intermediate Representations (IR)
that can be manipulated using Python functions to analyse scores or corpora.
In these IR, obtained by the parsing of XML documents,
the timings are expressed both as symbolic CWMN note values, % (note type).
and, in parallel, 
as numerical values (number of beats), 
integers, floating point numbers, or, optionally rational numbers, according to the case.
%The structures used in these framework are essentially linear, with markups for hierarchical container such as bars or tuplets, 
%not far conceptually to the XML encodings counterparts
%(from which they can be build by XML parsing). 
%But they are easier to process in functions for the purpose of analyse of scores or corpora.

\paragraph{Tree-structured representations.}
A third approach for the representation of timings in music % followed in this paper, 
consists in encoding musical durations in tree structures.
This idea was proposed as early as in~\cite{Longuet-Higgins76perception}
and has been used in domains such as Computer Assisted Composition, 
with PWGL~\cite{Laurson09PWGL} and OpenMusic Rhythm Trees (RT)~\cite{Agon02RRR},
or Computational Musicology, for the analysis of scores: 
\cite{LerdahlJackendoff83GTTM,Yust18organizedtime,Rohrmeier20rhythm}. % \cite{Rohrmeier11jmm}.
%
% this paper
%\paragraph{This paper.}
Following the same principle, % above tradition of tree-based representations of time in music,
%// encoding the metric and rhythmic structure of a music in trees  //
we propose a representation % of music scores 
called Tree Score Model (TSM), 
where the content of a music score is encoded into one labeled Directed Acyclic Graph (dag). 
This model, 
defined in Section~\ref{sec:model}, 
acts as an IR % of score content 
used for various tasks presented in following sections.
The metrical and rhythmic content of a score
are encoded directly, and exclusively, into the structure of a dag, in the sense that, 
roughly speaking, every branching corresponds to the division of a musical time interval.
More specifically, the leaf nodes of a TSM dag are labelled with basic events (notes, rests, etc.), 
and its inner nodes are labelled with operators acting on time intervals, 
% functions associating several sub-intervals (one per child)  with a time given interval. 
for instance by splitting one interval into sub-intervals of equal duration, 
or into one bar\footnote{Thorough the paper, we use the term of \emph{bar} for a measure, to avoid confusion with similarity or complexity metrics.}
and the remaining, or also by duplicating intervals, for concurrent voice creation.
In this way, one can associate a time interval with each node of the dag.
%therefore, all duration values in the score are encoded directly, and only, in the structure of the dag.

% justification, discussion
%***it has been observed since long*** 
Using tree-like structures for the representation of rhythm and metre %durations in music 
makes sense musically, for several reasons.
%in the case of TSM or the other representation mentioned above.
In CWMN the duration of the symbols is defined \emph{hierarchically}, 
based on division of time: 
%the duration of one symbol is defined by dividing the duration another \eg 
there are two half notes in a whole note, two quarter note in a half note, \etc.
% tree picture (log representation):
However, the duration associated with a symbol in a musical score 
is generally not defined solely by that symbol on its own, % in isolation, %locally 
but may also depend on the surrounding \emph{context}.
In particular, tuplets (possibly nested) act as duration modifiers:
a eight-note does not have the same duration when it is located inside or outside a triplet.
In general, music scores embed a hierarchy of nested nonlocal dependencies.
Explicit groupings, with structures such as beaming, 
eases readability and provides precious performance indication.
%
%Along the same lines, % more generally,
%musicians, when reading scores for performance or analysis, or writing them, 
%do not reason locally, but hierarchically.
This argues in favor of using grammatical formalisms 
% instead of strictly sequential algorithms
for the syntactic processing of musical data, % digital musical scores
% either for analysis or 
in applications such as music analysis (computational musicology)
\cite{LerdahlJackendoff83GTTM,Rohrmeier11jmm} %\cite{LerdahlJackendoff96GTTM} 
% second is harmony 
% for information retrieval
%and performance and perception studies
or cognitive studies
% experimental psychology, cognitive neuroscience 
\cite{Bod02structural,Rohrmeier13hierarchical}.
%\cite{Lerdahl13syntax}
%\cite{Jackendoff09parallels}
% A consequence of the necessity to consider contextual information 
% is that music scores, seen as sequences of symbols, does not constitute a regular language. 
% This fact complicates the use of strictly sequential (left-to-right) procedures for the analysis and IR on music score material, 
% and advocates for the use of formalisms and algorithms suited for tree processing~\cite{Rohrmeier11jmm,etc}.
Furthermore, 
with direct representation in the form of structures akin of syntax trees, 
certain % syntactic 
constraints of CWMN are satisfied naturally, 
such as the requirement to adhere to the length of measures, as defined by their time signature.
%\florent{section automates ?}
%some other are easy to verify (TSM tree = parse tree) \eg by tree automata formalisms

\begin{figure}
\begin{center}
\begin{tabular}{ccc}
\raisebox{-8pt}{\includegraphics[height=9mm]{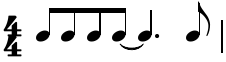}} & 
is preferable to & 
\raisebox{-8pt}{\includegraphics[height=9mm]{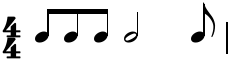}} \\
\raisebox{-8pt}{\includegraphics[height=9mm]{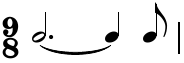}} & 
is preferable to & 
\raisebox{-8pt}{\includegraphics[height=9mm]{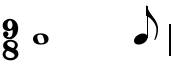}} 
\end{tabular}
\end{center}
\caption{Exposing beat positions (examples from~\cite{Gould11Notation}).}
\label{fig:meter-Gould}
\end{figure}

Another compelling  argument in favour of tree-structured representations
comes from the notion of \emph{metre}, 
\ie the principle that all time positions are of not equal importance 
but are organised hierarchically~\cite{Cooper63rhythmic,LerdahlJackendoff83GTTM,McLeod17meter}. % GTTM
This information, crucial for performance, 
is made explicit with the definition of a hierarchy of beats and sub-beats from a time signature.
For instance, in a 3/4 measure, 
there are 3 beats and each beat divides into 2 subbeats 
(further divisions, under subbeats, are by 2),  %(each sub-beat divides furthermore into 2 sub-subbeats \etc)
whereas in a 6/8 measure, 
there are 2 beats divided into 3 subbeats (see Figure~\ref{fig:timesig}).
In CWMN, %music notation, 
\florent{engraving}
it is recommended to highlight some time points which are high in the metre hierarchy, 
\eg the middle (third beat) of a 4/4 measure \cite{Gould11Notation}.
This can be done by using ties instead of long or dotted symbols, % in order to sum durations
see Figure~\ref{fig:meter-Gould} and~\ref{fig:meter-trees} for the associated TSM dags.

\paragraph{Originality.}
Let us mention some key principles that set TSM apart from other tree-structured representations of music mentioned above,
\begin{itemize}
\item[$(i)$] it is a model of CWMN, no more, no less;
\item[$(ii)$] time values are encoded directly in a tree-like structure, 
              without involving numerical neither symbolic tags;
\item[$(iii)$] it provides a multi-scale operator for voice separation (concurrency).
\end{itemize}

Point $(i)$ might sounds too restrictive. % like a too reasonable ambition. 
% written music
Music scores represent music only partially, 
and account for just a small fraction of the total body of available musical data.
On the other hand, besides notes and their durations, 
music scores contain a lot of exploitable performance-related informations
(see the above remark about ties, and also beaming, dynamics, articulations...)
that is not present in MIDI-like or other geometrical representations.
%These additional elements provide a more complete picture of the musical performance and are crucial for a full understanding of the piece.
%They have been essential in the musical practice for centuries, 
%for exchange, preservation, and teaching, and are certainly a topic worth studying.
%The fact that the CWMN format has changed very little over time is further evidence of its robustness.
Moreover, TSM is an open model and there is some room for extensions 
\eg for helping procedures of analysis or to store their outcome.

About $(ii)$, the nodes of the rhythm tree models like \cite{Agon02RRR,Rohrmeier20rhythm}
have some quantitative numerical or symbolic attributes for the representation of durations, 
for instance for the extension of a note with dots, or the merge of several notes into one
(such as the half and whole notes in Figure~\ref{fig:meter-Gould}).
There are no such attributes in TSM, 
in which all time-related information is deduced exclusively from the shape of the dags. 
%\florent{mv (rem.) to cl}
%(however, in practice, node durations can be memorised for efficiency, in order to avoid too much re-traversal of trees).
In particular, in the TSM representation, 
note extensions and merging are represented by nodes with several incoming edges
(see \eg Figure~\ref{fig:meter-trees} for the dag representations of the examples in Figure~\ref{fig:meter-Gould}).
This original feature is the main reason for using dags instead of trees.
The above principle~$(ii)$ is not merely a matter of taste.
% above restriction: no numerical attributes
% and feature: shared node encodings
It also allows for the application of formal frameworks
dealing with finite trees and dags labeled by symbols drawn from a finite alphabet, 
opening up perspectives for the processing of musical information.
%We mention some of these frameworks below.
%\florent{ouvre des perspectives en terme de traitement de l'information musicale}
%Like Rhythm Trees mentioned above, 
%our dags encode the metric and rhythmic structure of a score. 
%One originality compared to former models 
%is the complete absence in TSM of attribute related to time in our model: 
%%A consequence of $(ii)$ is that there are no attribute related to time in our model: 
%onsets (time positions of events) and durations are all encoded solely in the tree structure and must be retrieved if needed
%(however, in practice, they can be memorised for efficiency, in order to avoid too much re-traversal of trees).
%In comparison, other models such as RT or Rohrmeier contain digital time values in the labels of their node.
%For instance, in RT, there are numbers and special symbol for dot. these are completely encoded int edges (possibly with sharing) in TSM.
%in Rohrmeier tree...
%%
%The principle of not including quantitative information about time among the attributes is not simply a matter of taste.
%It also enables to use traditional frameworks for processing finite tree structures with label in a finite domain, 
%such as ** transition Th. Motivations **

\newcommand{\parallelsum}{\mathbin{\!/\mkern-5mu/\!}}
Principle $(iii)$ addresses a general problem with rhythm trees, 
namely the management of concurrent voices: % polyphony
if two monophonic voices are each represented by a tree, say $t_1$ and $t_2$
%(\eg on the scale of a measure or a larger section, or even the entire score),
these two voices are typically placed in parallel by combining the two corresponding trees
using a binary operator, $\parallelsum(t_1, t_2)$.
%with the trees serving as its two operands.
In this representation, the content of the two voices is desynchronized:
two simultaneous events in distinct voices will be distant in the tree (with no explicit relationship between them),
and traversing the tree in depth-first order is not chronological.
TSM provides a parallelization operator called $\Fork$ (voice creation) that can appear at any level in the tree:
at the root (top of score), at the beginning of a measure 
(for voices of length 1 measure , like in MusicXML~\cite{MusicXML} and MEI~\cite{MEI}),
or at lower hierarchical levels (beat, sub-beat, \etc), down to the lowest possible level 
for a synchronization between voices.
This flexibility in representation makes sense
thanks to one formal framework for transformation by rewriting,
which allows these $\Fork$ symbols to be moved up or down in the hierarchy.
 
\paragraph{Formal frameworks.}
% perspectives en recherche d'information, de comparaison de partitions, de transcription MIDI vers partition, etc.
% using trees is useful algorithmically, 
We shall consider in this paper three tree-related formalisms that can be used
for processing TSM dags, in order to reason about musical notation:
%let us mention the following ones:
%Using frameworks and tools for symbolic processing and reasoning about music notation: 
\begin{itemize}
\item transformation by tree and dag rewrite rules and equations (Section~\ref{sec:TRS}), 
	  and application to music transcription (Section~\ref{sec:transcription}),  
\item formal tree and dag languages (unweighted and weighted, Section~\ref{sec:language}), 
	  finite representations of infinite set of scores (schemas) ensuring some syntactical constraints,
	  and parsing techniques applied to transcription, % (also Section~\ref{sec:transcription}),
\item tree- and graph-based metrics, \eg for evaluating similarity distances (Section~\ref{sec:diff}), 
      or the difficulty to read or to play some scores...
\end{itemize}
One problem related to the above formalisms is the possibility
to define a canonical representation of a given score (a \emph{normal form} that shall be unique). % (unique representative)
This important issue, related to the property of disambiguation, 
is discussed in Section~\ref{sec:NF} in the context of comparison of digital scores.
%moreover, properties ensured 
%- logarithm time access to leaves
Also discussed below, 
is the possibility offered by TSM, as a faithful representation of musical notation, 
to support several alternative notations for the same musical content,
\eg with or without ties
(Figures~\ref{fig:meter-Gould} and~\ref{fig:meter-trees}),
and switch between them with transformation rules of Section~\ref{sec:TRS}.
%raise interesting questions
More generally, language theoretic formalisms (grammars, Section~\ref{sec:language}) 
offer a formal way to express syntactic \emph{constraints}, or preferences, in term of musical notation, 
and algorithms for checking them, 
and rewriting rules of Section~\ref{sec:TRS} can be used 
to automatically transform one notation into a preferred one, 
or for \emph{normalization}.
%** notion of canonical representation discussed below 

\paragraph{Applications.}
Finally, %in order to ...
we succinctly describe in Sections~\ref{sec:diff} and~\ref{sec:transcription} 
how this unified framework has been applied to two different tasks:
firstly, the identification of differences between music scores, 
and computation of similarity metrics, % (Section~\ref{sec:diff})
and secondly, MIDI-to-score transcription. % (Section~\ref{sec:transcription}).
We also mention quickly (Section~\ref{sec:library}) its implementation of TSM as an available library.
%\paragraph{Related Work.}

%%%%%%%%%%%%%%%%%%%%%%%%%%%%%%%%%%%%%%%%%%%%%%%%%%
%% Model
%%%%%%%%%%%%%%%%%%%%%%%%%%%%%%%%%%%%%%%%%%%%%%%%%%
\section{Model Definition}\label{sec:model}\label{sec:definition}
In this section, we describe the Tree Score Model (TSM),
and the labelled graphs that it is using to encode 
the rhythmic and metric content of a score.

%\subsection{DAG Encoding of Music Score Content/Durations}

\subsection{Ordered Directed Acyclic Graphs}\label{sec:dag}
Let $\graph$ be an directed %oriented 
graph composed of a set of \emph{nodes} $\V$ and
a multiset $\E$ of elements of $\V \times \V$ called \emph{edges}.
If a pair of node $\< v_1, v_2>$ occurs more than once in $\E$, 
the number of occurrences is called its \emph{multiplicity}.
For every edge $e = \< v_1, v_2> \in \E$, 
we write $\src(e) = v_1$ and $\target(e) = v_2$.

The graph $\graph$ is called \emph{ordered} if there exists an ordering relation $<$ on $\E$
such that, for every node $v \in \V$, 
the set $\{ e \in \E \mid \target(e) = v\}$ of edges incoming to ~$v$, 
as well as the set $\{ e \in \E \mid \src(e) = v\}$ of edges outgoing from~$v$, 
are totally ordered by $<$.
We denote respectively by $\incoming(v)$ and $\outgoing(v)$ the two latter sequences of edges, 
ordered by $<$. By abuse, we sometimes use the same notation for 
the ordered sequences (possibly with repetitions)
containing the source nodes (resp. target nodes) of those edges.
The cardinalities $|\incoming(v)|$ and $|\outgoing(v)|$ are respectively called 
\emph{in-degree} and \emph{out-degree} of $v$. %incoming and outgoing \emph{arities} of $v$.
%(counting multiplicities).
The node $v$ of $\graph$ is called \emph{shared} if its in-degree is strictly larger than one, 
it is called a \emph{root} if its in-degree is zero, % its incoming arity is zero,
and a \emph{leaf} if its out-degree is zero. %its outgoing arity is zero.
Non-leaf nodes are called \emph{inner}.
The graph $\graph$ is called \emph{rooted} if it has exactly one root node.

A \emph{path} in $\graph$ is a sequence $e_1, \ldots, e_n$ of edges such that for 
all $1 \leq i < n$, $\target(e_i) = \src(e_{i+1})$.
The graph $\graph$ is called \emph{acyclic}
if it contains no path of non-null length
starting and ending with the same node. %from a node to itself.
It is called \emph{connected} if for every two nodes $v \neq v'$,
there exists a sequence of nodes $\< v_0,\ldots, v_n>$
with $v_0 = v$, $v_n = v'$ and got every $0 \leq i < n$, 
$\< v_i, v_{i+1}> \in \E$ or $\< v_i, v_{i+1}> \in \E$.

In the following, we shall consider only directed graphs which are 
ordered, acyclic and rooted,  % and planar ?
that we call, for short, \emph{TSM dags} (Directed Acyclic Graphs). 
Note that every such graph is connected.
Such a graph is called a \emph{tree} when the in-degree of every node is at most one.
%Furthermore, TSM dags are \emph{labeled}, in the sense that each node
%is assigned a label belonging to a certain alphabet.

%formal restriction on dags

%\paragraph{Encoding of Time Values.}
\subsection{Time Intervals}\label{sec:interval}
We consider time values expressed as number of bars, using positive rational numbers in $\mathbb{Q}^+$.
The conversion to another time unit such as \eg the beat or \emph{quarterlength}~\cite{Cuthbert10music21} 
is straightforward as long as one time signature is associated to each bar.
%One advantage of using the bar as a time unit, instead of e.g. the beat, 
%is that is gives direct access
In order to deal with the case of music organised without bar structure, 
we shall consider implicitly that musical events are grouped in 1/4 bars.

Each musical event represented in TSM is associated a
\emph{time interval} (also called \emph{time-span}), 
closed on the left and open on the right, denoted by $[\tau, \tau'[$, 
where $\tau \in \mathbb{Q}^+$ is called starting timepoint 
and $\tau' \in \mathbb{Q}^+ \cup \{ +\infty \}$ the ending timepoint
with $\tau < \tau'$.
%with $\tau_0 \leq \tau_1$
This definition includes the empty interval  $[\tau, \tau[$.
%A time interval,  is associated to every node $p$ and every edge $e$ of a SM, 
%let us denote it $\interval(p)$ or $\interval(e)$.

In our representation of a music score as a TSM dag $\tsmdag$, 
each node $v$ and each edge $e$ is associated with a time interval, 
denoted respectively as $\interval(v)$ and $\interval(e)$, 
and defined as follows.

%\noindent
The root node is associated with a fixed interval covering the whole score.
It can be of the form $[\tau, \tau'[$ with $\tau, \tau' \in \mathbb{Q}^+$, 
or of the form $[\tau, +\infty[$ 
%(typically $\tau = 0$))
when the duration of the score to model is unknown, 
\eg when the score is in construction.

%\noindent
For a node $v$, the intervals associated to the edges of $\outgoing(v)$ % outgoing from $v$ 
depend on the interval $\interval(v)$ of $v$ and on its label. 
More precisely, the label of every inner node represents an operator dividing the time interval of $v$ 
into sub-intervals, one for each outgoing edge.
The different cases of labels are presented in details in Section~\ref{sec:operators}.

%\noindent
Finally, the interval associated to a non-root node $v$ is the union of the intervals of its incoming edges in $\incoming(v)$.
In particular, we assume a syntactic restriction on the TSM dags ensuring that the list of intervals associated to the 
incoming edges in $\incoming(v)$ form a partition that can be summed into a single time interval.

\subsection{Node Labels}\label{sec:label}\label{sec:alphabet}
TSM dags are \emph{labeled}, in the sense that each node
is assigned a label belonging to a doubly ranked alphabet $\Alphabet$.
Each symbol of $a \in \Alphabet$ is given 
an \emph{incoming arity}, denoted by $\inarity(a)$, 
and an \emph{outgoing arity}, denoted by $\outarity(a)$.
We sometimes write $\Alphabet_{i, o}$ for the subset of symbols of $\Alphabet$
with incoming arity~$i$ and outgoing arity~$o$, 
and $\Alphabet_{*, o}$, resp. $\Alphabet_{i, *}$
for $\cup_{i \geq 0} \Alphabet_{i, o}$, % \displaystyle\mathop
resp. for $\cup_{o \geq 0} \Alphabet_{i, o}$.
%(each of $i$ and $o$ may be omitted, depending on the context).
Labeling respects the arities: if a node $v$ in a TSM dag $\tsmdag$ is labeled with $a \in \Alphabet$
(we denote this as $\lab(v) = a$), then it holds that
$| \incoming(v) | = \inarity(a)$ and  $| \outgoing(v) | = \outarity(a)$.
We describe in Sections~\ref{sec:leaves} and~\ref{sec:inner} the symbols of $\Alphabet$  used in TSM.
%In the following descriptions, we assume that the node labelled by the symbol is $p$
%and its outpoing edges are $e_1,\ldots, e_n$ (for $\outgoing(p) = n > 0$).

%Some restrictions apply (it is a multi sorted signature).

% Musical elements
\subsubsection{Leaf Labels} 
\label{sec:leaf}\label{sec:leaves}
We start with the description of the symbols of $\Alphabet_{*, 0}$, with an outgoing arity 0, 
\ie those that will label leaf nodes, and represent basic score elements. % (notes, rests etc). 
%They can have one of the following labels.

\paragraph{$\Note$:} 
Note labels have several attributes. 
Some attributes are related to  \emph{pitch}, like 
midi number (in general a key number on a piano keyboard, in 0..87), 
note name (in $\LA$...$\SOL$), 
octave number, 
accidental symbol,
whether this accidental shall be printed \etc.
Some other possible attributes, related or not to engraving, include
a stem direction (up or down), 
the shape of the head, the presence or not of tremolo marks \etc.
The details about these attributes are out of the scope of this paper,
we shall focus here on the aspects related to rhythm and pitch.
 
A \emph{grace-note} is simply a node labeled with $\Note$
and with an empty associated time interval
(there is no special label or label attribute for grace notes).
We will see below how to construct empty intervals with the label $\Deco$.
%\begin{description}
%\item restriction: the time interval of the labelled node is finite:
%$\interval(p) = [\tau, \tau'[$, $\tau, \tau'\in \mathbb{Q}^+$. 
%\end{description}

\paragraph{$\Tie$:}
This special symbol represents a note that is tied to the previous one,
\ie a note's continuation. % or rest using a tie.
It can have the same attributes as the label $\Note$.

%\begin{description}
%\item restriction: the time interval of the labelled node is finite.
%\item TS: extend duration of previous 
%leaf\footnote{(*) to be defined precisely, see remark below.}.
%\end{description}

%\paragraph{$\ChordCont$:} 
%This label corresponds to the continuation of a chord by another chord all tied to the previous.
%\florent{suppr. $\ChordCont$:no piano-roll semantics}
%It is actually a convenience that could also build with the symbol $\Chord$ described below
%and $\Tie$ symbols.

\paragraph{$\Rest$:} This label is necessary to fill empty space.
An attribute determines whether the rest shall be printed or not.
In the latter case, the rest acts as padding in a voice.
%rest (arity 0)
%\begin{description}
%\item restriction: the time interval of the labelled node is finite.
%\end{description}

% A pseudo-leaf is a leaf node labelled by one of the above or by  $\Chord$.

\subsubsection{Inner Labels: Time Span Operators}\label{sec:operators}\label{sec:inner} 
We now describe the symbols of $\Alphabet$ with non-null outgoing arity, 
that will label inner nodes.
As explained in Section~\ref{sec:interval}, 
%they all correspond to operators acting on time intervals, for different purposes.
every symbol $a \in \Alphabet_{i, o}$ with $o >0$
is associated a time semantics function, 
also denoted $a$ for simplicity, 
mapping the interval $\interval(v)$ of a node $v$ labelled with $a$, 
and a number $i$ of outgoing edge from $v$, $1 \leq i \leq \outarity(a)$, 
into an interval included in $\interval(v)$.
It means that if $\lab(v) = a$ 
and $\outgoing(v) = \< e_1,\ldots, e_{\outarity(a)}>$ 
(remember that it is an ordered sequence), 
then for all $1 \leq i \leq \outarity(a)$, 
\( \interval(e_i) = a(\interval(v), i \). % \subseteq \interval(v). 

\paragraph{$\Div_n$:} 
Such an operator, subscripted by its outgoing arity $n > 1$, % to ease readability, 
is the division of one time interval into $n$ sub-intervals of equal length. 
\[ \Div_n\bigl([\tau, \tau'[, i \bigr) = \left[\tau + \frac{(i-1) \delta}{n}, \tau + \frac{i \delta}{n}\right[ \]
where $\tau, \tau' \in \mathbb{Q}$, $\tau \leq \tau'$, $1 \leq i \leq n$
and $\delta = \tau' - \tau$.
Note that $\Div_n$ is not defined on intervals of the form $[\tau, +\infty[$.

\begin{figure}
\begin{center}
\begin{tabular}{ccc}
% correct:
\(
\begin{tikzpicture} [baseline,-,thick]
\tikzstyle{level 1}=[level distance=10mm,sibling distance=12mm]
\tikzstyle{level 2}=[level distance=10mm,sibling distance=6mm]
\tikzstyle{level 3}=[level distance=10mm,sibling distance=5mm]
\node(share0) {$\Div_4$} 
	child { node {$\Div_2$} 
		child { node {$\note$} }
		child { node {$\note$} } }
	child { node {$\Div_2$} 
		child { node {$\note$} }
		child { node {$\note$} } }
	child[sibling distance=6mm] { node {$\ $} edge from parent [draw=none] } 
	child[sibling distance=6mm] { node {$\Div_2$} 
		child { node(share1) {$\Tie$} }
		child { node {$\note$} } };
\draw (share0) to (share1);	% to [bend right=45]
\end{tikzpicture}
\) &
is preferable to &
% wrong:
\(
\begin{tikzpicture} [baseline,-,thick]
\tikzstyle{level 1}=[level distance=10mm,sibling distance=11mm]
\tikzstyle{level 2}=[level distance=10mm,sibling distance=6mm]
\tikzstyle{level 3}=[level distance=10mm,sibling distance=5mm]
\node(share0) {$\Div_4$} 
	child { node {$\Div_2$} 
		child { node {$\note$} }
		child { node {$\note$} } }
	child { node(share1) {$\Div_2$} 
		child { node {$\note$} }
		child[sibling distance=16mm] { node(share4) {$\note$} } }
	child[sibling distance=6mm] { node {$\ $}  edge from parent [draw=none] } 
	child[sibling distance=6mm] { node(share1) {$\Div_2$} 
		child { node {$\ $}  edge from parent [draw=none] }
		child { node {$\note$} } };
\draw (share0) to (share4);	
\draw (share1) to (share4);	
\end{tikzpicture}
\) \\
%correct:
\(
\begin{tikzpicture} [baseline,-,thick]
\tikzstyle{level 1}=[level distance=10mm,sibling distance=10mm]
\tikzstyle{level 2}=[level distance=10mm,sibling distance=6mm]
\tikzstyle{level 3}=[level distance=10mm,sibling distance=5mm]
\node {$\Div_3$} 
	child { node {$\note$} edge from parent [double] }
	child { node {$\Div_3$} 
		child { node {$\Tie$} edge from parent [double] }
		child { node {$\note$} } };
\end{tikzpicture}
\) &
% wrong:
is preferable to &
\(
\begin{tikzpicture} [baseline,-,thick]
\tikzstyle{level 1}=[level distance=10mm,sibling distance=10mm]
\tikzstyle{level 2}=[level distance=10mm,sibling distance=6mm]
\tikzstyle{level 3}=[level distance=10mm,sibling distance=5mm]
\node(share0) {$\Div_3$} 
	child { node {$\ $} edge from parent [draw=none] }
	child { node {$\Div_3$} 
		child { node(share1) {$\note$} edge from parent [double] }
		child { node {$\note$} } };
\draw [double] (share0) to[bend right=45] (share1);
\end{tikzpicture}
\)
\end{tabular}
\end{center}
\caption{TSM dags with shared nodes corresponding to the bars of Figure~\ref{fig:meter-Gould}.}
\label{fig:meter-trees}
\end{figure}
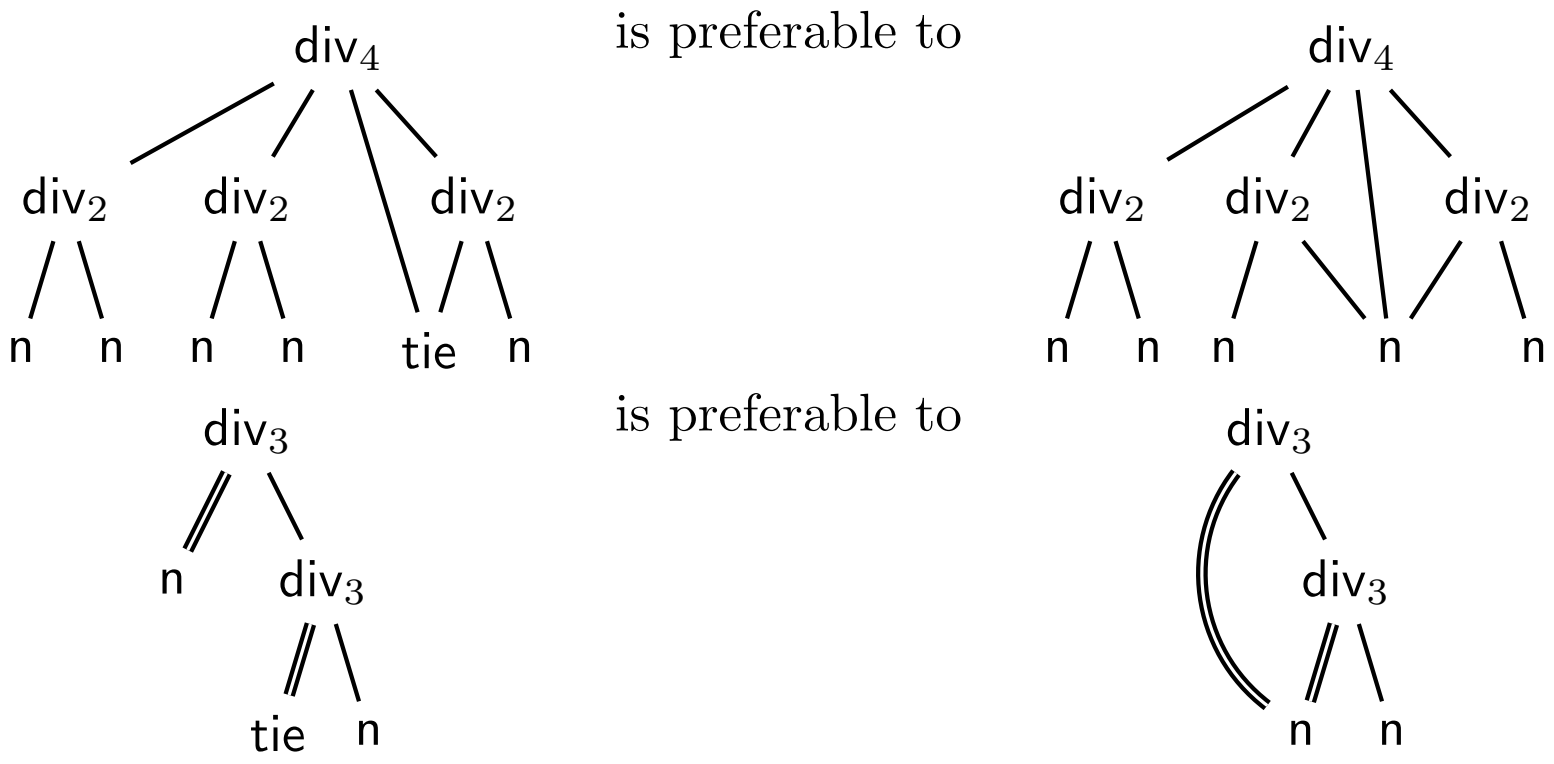

The symbol $\Div_n$ may represent a tuplet, 
sometimes also called \emph{irregular division}, see~\cite{Gould11Notation} chapter~7, 
%for some $n \geq 2$, 
depending on the time signature and the position of the node in the TSM dag, 
see Example~\ref{ex:ratio}, Figure~\ref{fig:ratios}.
In this case, the tuplet numeral, either one or two digits 
of the form $n:p$ ($n$ in the time of $p$), 
may be included as an attribute.
But a symbol $\Div_n$ can also represent \emph{regular} divisions, 
as defined by the time signature (beat, sub-beat, \etc), 
without tuplet annotations, 
as in Examples~\ref{ex:div1}, \ref{ex:shared},  \ref{ex:meter-trees}, 
respectively Figures~\ref{fig:div1},~\ref{fig:shared}, \ref{fig:meter-trees}
(see also Figure~\ref{fig:timesig}).

\input{fig-div1}

\begin{example}\label{ex:div1}
In Figure~\ref{fig:div1}, 
we have two TSM dags encoding the content of two bars.
For the sake of readability,  we write note names instead of the label $\Note$.

In the TSM dag below the 2/4 bar, 
the top $\Div_2$ corresponds to the division of the bar into two beats, as defined by the time signature.
The first beat is a rest.
In the second beat, we have three more nested divisions with $\Div_2$.
With a time interval $[0, 1[$ for the whole bar (root node), 
the interval of the leaf node labeled with $\Rest$ is $[0, \frac{1}{2}[$, 
and for the leaves 
$\FA_5$,  $\SOL_5$,  $\MI_5$, $\RE_5$, 
we have respectively
$[\frac{1}{2}, \frac{3}{4}[$, 
$[\frac{3}{4}, \frac{7}{8}[$, 
$[\frac{7}{8}, \frac{15}{16}[$, 
and $[\frac{15}{16}, 1[$.

In the TSM dag below the 3/4 bar, 
the root symbol $\Div_3$ divides the content into~3 beats.
In the second half of the first beat, 
we have a triplet of sixteenth notes also labeled with $\Div_3$.
An attribute of this symbol can signal that the tuplet number 3 must be printed, 
but we omit such details here.
We shall explain below the construction of the grace note $\RE_5$ in the third beat,  
with an embedding into the symbol $\Deco$. \endex
\end{example}

It is allowed to have so called shared dag nodes, with more than one incoming edge (unlike tree nodes).
This can be used to sum several durations in the same leaf.
In particular, we use this feature to represent dotted notes;
There is no such thing as a symbol or attribute for a dot in TSM.

\input{fig-shared}

\begin{example}\label{ex:shared}
Figure~\ref{fig:shared} shows some TSM dags with shared nodes. 
In the first example, the shared node represents a dotted quarter note, 
with two incoming edges: one with the duration of a eighth note, the next with the duration of a quarter note.
In the second example, the shared node represents a double dotted note, 
with three incoming edges with intervals of respective duration a quarter, a eighth and a sixteenth note.

The two last examples represent the same durations, proportionally, in two different ways.
In both examples, 
we have chosen to follow the time signature numerator for the arity of the root symbol.
\endex
\end{example}

The choice, at the end of Example~\ref{ex:shared}, 
to follow the metre defined by the time signature 
for setting the outgoing arity of the $\Div$ symbol at the top of a bar, 
is made systematic in Section~\ref{sec:unambiguity}, 
which describes how to construct a TSM representation
of a given score in an unambiguous way. 

\begin{example}\label{ex:meter-trees}
Figure~\ref{fig:meter-trees} shows dag representations of the content of 
the four bars in Figure~\ref{fig:meter-Gould}.
The node $\Tie$ starting on the third beat of the first 4/4 bar (upper left corner) 
has two incoming edges.
The first edge corresponds to the duration of one quarter note 
(third edge outgoing from the root $\Div_4$)
and the second one to one eight note 
(first outgoing edge from the last node labeled with $\Div_2$, on fourth beat).
Consequently, the time interval of this $\Tie$ node is the union
$[\frac{1}{2},  \frac{3}{4}[ \cup [\frac{3}{4}, \frac{7}{8}[ = [ \frac{1}{2}, \frac{7}{8}[$, 
which corresponds to the duration $\frac{3}{8}$ of one dotted quarter note in a bar with the time signature 4/4.

The node corresponding to the fourth note in the second 4/4 bar (upper right corner) 
has one more incoming edge than the above $\Tie$, 
which is the second outgoing edge from the from the second node labeled with $\Div_2$ (on second beat), 
of duration one eight note. 
Altogether, this gives to the time interval of this node a length of $\frac{1}{2}$ (half note). 

Some observations about the two dags corresponding to the 9/8 bars
(second line of  Figure~\ref{fig:meter-trees}).
First, the two levels of division, with $\Div_3$, correspond to the regular division 
into beats and sub-beats defined by the compound time signature 9/8
(see Section~\ref{sec:unambiguity}).
Second, the first note in the first 9/8 bar (lower left corner)
has two incoming edges, 
sourced into the root node. This gives a duration of $\frac{2}{3}$ to this note, 
which corresponds to a dotted half note in a 9/8 bar.
Note that the two first edges outgoing from the root have the same source and target.
In the second 9/8 bar (lower right corner), the first note has four incoming edges, corresponding to a duration 
$\frac{2}{3} + \frac{2}{9} = \frac{8}{9}$ of a whole note in a bar with the time signature 9/8 .
\endex
\end{example}

% !TEX root = TSM.tex

The dags in the above examples~\ref{ex:shared} and~\ref{ex:meter-trees} 
illustrate the possibility offered, 
in TSM, to choose between node sharing and the label $\Tie$ in order
to sum durations, as suggested in Introduction.
We will present in Section~\ref{sec:rew-tieshare} some formalisms 
to transform one construction into the other.

Another feature that can be represented with shared nodes is 
the ratio notation of the form $n:p$, that reads "$n$ in the time of $p$".
For this purpose, we use a shared node with $p$ incoming edges, and labeled with $\Div_n$, 
hence with $n$ outgoing edges.

\begin{example}\label{ex:ratio}
In Figure~\ref{fig:ratios} are displayed three examples of 
ratio notations found in references \cite{Gould11Notation,Read1978};
%from different sources~\cite{Gould11Notation,Read1978};
the third one is a rhythm from 
\textit{Three pieces for piano} by Brian Ferneyhough~\cite{Read1978}.
Each example contains one node labeled with $\Div_n$, 
with $p > 1$ incoming and $n$ outgoing edges, 
corresponding to a ratio $n:p$.
\endex
\end{example}

\input{fig-ratios}

\paragraph{$\Deco$:} 
This symbol of outgoing arity 2 enables the introduction of grace notes. 
%The associated operator 
It divides one time interval $[\tau, \tau'[$ into, 
on the one side, the interval $[\tau, \tau[$ of length~0 (for the ornament), 
and, on the other side, a copy of $[\tau, \tau'[$ for a decorated element, 
that shall be either a note or a chord.
\[ \Deco\bigl([\tau, \tau'[, 1 \bigr) = [\tau,  \tau[ \qquad \Deco\bigl([\tau, \tau'[, 2 \bigr) = [\tau,  \tau'[ \]
where $\tau, \tau' \in \mathbb{Q}$, $\tau < \tau'$. 
$\Deco$ is not defined on intervals of the form $[\tau, +\infty[$.

\begin{example}\label{ex:gracenote}
The grace note $\RE_5$ and the following decorated note $\DO_5$ in the last beat of the second bar (of time signature 3/4) 
in Figure~\ref{fig:div1}
are represented by the sub-dag $\Deco(\RE_5, \DO_5)$, 
where the labels $\RE_5$ and $\DO_5$ are actually $\Note$ with the appropriate pitch attributes.
\endex
\end{example}

The ornament sub-dag under $\Deco$ can possibly be a note (appoggiatura or acciaccatura), 
a chord (grace chord)
or another structure rooted with $\Div$ when there are several grace notes or grace chords
(see Example~\ref{ex:deco2} below).

We also consider another symbol  $\iDeco$ (inverse $\Deco$)
for expressing that the decoration (grace notes) is after the decorated element.
%One boolean attribute of $\Deco$  Let us call $\Deco^{-1}$ the symbol with this flag on. 
\[ \iDeco\bigl([\tau, \tau'[, 1 \bigr) = [\tau,  \tau'[ \qquad \iDeco\bigl([\tau, \tau'[, 2 \bigr) = [\tau',  \tau'[ \]
where $\tau, \tau' \in \mathbb{Q}$, $\tau < \tau'$. 

\begin{example}\label{ex:deco2}
Figure~\ref{fig:deco2} shows a variation of the 2/4 bar from Figure~\ref{fig:div1},
in which the two shortest notes, $\MI_5$ and $\RE_5$, are replaced by grace notes
that decorate the eighth note $\SOL_5$ and are placed after it.
The dag representation uses the symbol $\iDeco$,
since the ornament is attached to the preceding note,
and a $\Div_2$ above the two grace notes, in the second argument of $\iDeco$.
\endex
\end{example}

\input{fig-deco2}

%Restriction: the second child is a $\Note$ or a $\Chord$.

\paragraph{$\Fork_n$:} 
This $n$-ary operator, with $n \geq 1$, 
duplicates $n$ times the same time interval, in order to create concurrent voices.
\[ \Fork_n\bigl([\tau, \tau'[, i \bigr) = [\tau,  \tau'[ \]
where $\tau \in \mathbb{Q}$, $\tau' \in \mathbb{Q} \cup \{ +\infty \}$, $1 \leq i \leq n$.

Nested $\Fork$ symbols are forbidden in TSM.
%voice fork (outgoing arity variadic $\geq 2$)

%\paragraph{$\emptyFork$:} 
%This symbol of outgoing arity 0
%represents a fork of empty voices. It is an alias for $\Fork(\Tie,\ldots, \Tie)$.
%\florent{suppr. (no piano-roll semantics)}

\paragraph{$\Chord_n$:} 
we have, for a chord of $n \geq 1$ notes, the same semantics as for $\Fork$.
%chord (outgoing arity arity variadic $\geq 2$)
\[ \Chord_n\bigl([\tau, \tau'[, i \bigr) = [\tau,  \tau'[ \]
where $\tau, \tau' \in \mathbb{Q}$, $1 \leq i \leq n$.

However, there are a few differences between $\Fork$ and $\Chord$
that justify the use of different symbols.
First, $\Chord$ is defined only on finite time intervals.
More importantly, the target node of every edge outgoing from $\Chord$
% must not be shared
must have an incoming degree one (the only parent is the $\Chord$ node), 
and must be labelled either with $\Note$ or with $\Tie$.

\paragraph{$\Bar$:}
This symbol has an incoming arity at most $1$, and an outgoing arity of~$2$.
Its operator splits one time interval into $\delta$ and the rest of the interval, 
where~$\delta$ is an attribute whose value is generally 1, 
but can also be strictly less or more, see below.
\[ \Bar\bigl([\tau, \tau'[, 1 \bigr) = [\tau,  \tau + \delta[ \qquad \Bar\bigl([\tau, \tau'[, 2 \bigr) = [\tau+\delta,  \tau'[ \]
where $\tau \in \mathbb{Q}$, $\tau' \in \mathbb{Q} \cup \{ +\infty \}$,
$\delta \in \mathbb{Q}$ is the duration attribute and $\tau +\delta \leq \tau'$. 

\input{fig-polonaise}

\begin{example}
Figure~\ref{fig:polonaise} shows the encoding as a TSM dag 
of two bars of a monophonic reduction of Polonaise %in D minor 
%from the Notebook for Anna Magdalena Bach 
BWV Anh~II~128.
The root function $\Bar$ divides the top time interval $[0, +\infty[$,
covering the whole extract %(durations are expressed in number of bars),
into the interval $[0, 1[$ of duration 1 bar and
$[1, +\infty[$ for the rest of the excerpt. 
In this example, for the sake of simplicity, we consider only~1 voice, 
hence the label $\Fork$ immediately below $\Bar$ has an outgoing arity of one
(it is not really necessary in this case).
The $\Div_3$ under $\Fork$ divides each bar into 3 beats.
\endex
\end{example}

An attribute $\delta < 1$ can be used to represent a pickup bar.
In this case, we can divide, with a symbol $\Div$, 
the content of the score as we would do for a regular bar with the same time signature
(see the remark after Example~\ref{ex:shared}, and Section~\ref{sec:unambiguity}), 
and use some padding (symbols $\Rest$ with a special attribute)
to fill the remaining space at the beggining or end of the bar (according to its position in the score).

An attribute $\delta > 1$ % integral
can be used for specific cases.
For instance,
an integral value for~$\delta$ can be used to represent a segment of several bars, 
similarly to a MEI \texttt{<section>} or \texttt{<repeat>} element~\cite{MEI}.
In this case, we can add a $\Div_\delta$ symbol as first child of $\Bar$, 
in order to divide the content into $\delta$ real bars. 
It is also possible to add more levels of nesting, to define a hierarchical score structure.
%or musicXML repeat and ending elements.
%
% In case of a tuplet across the barline, see \cite{Gould11Notation} page 210, 
% we can also let $\delta = 2$ (or a larger integral value if this happens in several successive bars), 
% add a $\Div_\delta$ symbol as first child of $\Bar$, 
% %in order to divide the content into $\delta$ real bars, 
% and use a shared node to represented the crossing tuplet.
%
One can also use a value of $\delta > 1$, which does not necessarily have to be an integer, 
in order to represent an overfull bar.
Although this situation is syntactically incorrect, it occurs frequently with data returned 
by Optical Music Recognition (OMR) systems.
% not clear what arity for $\Div$ in such a bar...
% in this case, use a "real" time signature à la Musescore
In this case, one case add some padding like for pickup bars.

%...generalisation to an outgoing arity arity $> 2$ for sections or volta 
%or encoding of overfull bars

\paragraph{$\dBar$:} 
This symbol of outgoing arity 0 is conveniently placed
as the last argument of a $\Bar$, to mark the end of a sequence of bars.
%marker for the end of last bar.

\subsection{Directives and other annotations} %Performance Instructions} %Annotations
The nodes in a TSM dag can also contain a list of performance directives, or other annotations of different kinds
(we use below the term of \emph{annotations} in a generic way).
%\florent{TBC annotations section}
Some \emph{local} annotations are attached to a single node
labeled with $\Note$, $\Tie$, $\Rest$ or $\Chord$, 
and apply to this element: 
articulations, fermata, 
and ornaments such as mordent, turn, trill.
Other {local} annotations apply at a specific point in time,
specified by the start or end date of the time interval associated with the node to which they are attached,
or by an explicit timestamp (expressed as a rational number of bars).
That includes local dynamic markings, key changes, tempo indications, breathing marks, and control marks (skips, etc.).
Finally, some annotations are \emph{spanning} between two time points, 
each of them being specified either by a node or by a timestamp:
slur, volta, octava, hairpin and other dynamic change with a range,
pedal, spanning trill, glissando...

An annotation whose application positions are all specified by timestamps is called \emph{floating}.
A list of floating annotations can be attached to a $\Bar$ node, 
when timestamps fall within the bar, 
or to the root node of the TSM dag.
%\florent{Root label?}
The other annotations are attached to the nodes on which they are positioned.
Some annotations related to the \emph{beaming} are also attached to the
nodes $\Note$, $\Tie$, $\Rest$, $\Chord$, and $\Tuplet$,
which we shall not present here.

Also attached to a $\Bar$ node, we have clefs, key signatures and time signatures.
We have deliberately omitted details regarding engraving-related elements, such as staves,
from this article, 
since it focuses primarily on the abstract representation of musical content rather than on layout.
Let us just mention that each of the three above elements, in $\Bar$, 
is associated to a staff number, 
and every leaf node labeled $\Note$, $\Tie$ or $\Rest$ has a specified staff number attribute.

\subsection{Construction of a TSM dag from a score} \label{sec:import}\label{sec:unambiguity}
% !TEX root = TSM.tex
%\label{sec:import}
Given a score, 
we can straightforwardly build a TSM dag that represents its the musical content.
The score can be parsed from a file in various format (MusicXML, MEI, Humdrum {kern}, \etc), 
% as long as it can 
and shall be presented as nested lists of the form described below.
The base elements are \emph{musical events} such as rests, notes, and chords,
each of which has a given start time and duration,
expressed as a number of measures in $\mathbb{Q}$.
Durations expressed in other time units (\eg beats, or \emph{quarterlength}~\cite{Cuthbert10music21})
can be converted to the number of measures using the current time signature.
We view grace notes and grace chords simply as notes or chords with a duration of zero.
We assume that the score imported is represented as a list of bars,
each bar containing a list of voices
(or, if there is only one voice, its content directly),
and that each voice (monophonic with chords) is represented as a nested list,
with intermediate levels of nesting corresponding to tuplets
(\emph{“irregular”} divisions, \cite{Gould11Notation} chapter~7).
We assume in this case that the arity of the tuplet is provided along with the list.

\begin{example}\label{ex:nestedlist}
Let us consider the single 3/4 bar, with a single voice,
in the right column of Figure~\ref{fig:div1} (see also Example~\ref{ex:div1}).
The list representing its content is: 
\[ L = \left[\FA_5:\frac{1}{6}, \tuplet{3}{\FA_5:\frac{1}{18}, \SOL_5:\frac{1}{18}, \LA_5:\frac{1}{18}}, 
        \SOL_5:\frac{1}{6}, \MI_5:\frac{1}{6}, \RE_5:0, \DO_5:\frac{1}{3}  \right], \]
where the notes in the score are represented by their name and octave number and their duration. 
The sublist $\tuplet{3}{\FA_5, \SOL_5, \LA_5}$ 
represents the tuplet of arity 3, 
and $\RE_5$ is a grace note that has duration 0.
\endex
\end{example}

In order to convert the above list hierarchy into a TSM dag,
we recursively transform the lists into smaller lists, by splitting them.
During the process, every list $L$ is associated with a start time $\start(L)$ and a duration $\dur(L)$.
When $L$ is a list representing the content of one voice in a bar, 
its duration $\dur(L)$ is~1 by convention.
A list~$L$ can be divided into $n \geq 1$ lists 
$\sublist{L}{1}{n}, \ldots, \sublist{L}{n}{n}$
of equal duration $\frac{\dur(L)}{n}$.
Every $\sublist{L}{i}{n}$, for $1 \leq i \leq n$, 
contains the elements of $L$ (events or nested lists)
with a start time between $\start(\sublist{L}{i}{n})$ (included) 
and $\start(\sublist{L}{i}{n}) + \dur(\sublist{L}{i}{n})$ (excluded).
%in the corresponding time interval $[\start(L), \start(L) + \dur(L)[$.
The end time of the last element of the sublist $\sublist{L}{i}{n}$ 
may be greater than $\start(\sublist{L}{i}{n}) + \dur(\sublist{L}{i}{n})$. % the end time of the interval.
In this case, we tag this last element as the start of a shared node (tag $\START$), 
and add to the beginning of $\sublist{L}{i+1}{n}$  
a special symbol representing the continuation ($\CONT$) or end ($\STOP$)
of this sharing.
If the last element of $\sublist{L}{i}{n}$ was $\CONT$ or $\STOP$, it is not tagged with $\START$.
\begin{example}\label{ex:import1}
In the first bar in Figure~\ref{fig:shared}, 
we have two notes $\LA_4$ and $\FA_4$ of respective durations 
$\frac{1}{4}$ and $\frac{3}{4}$.
Splitting the list $L = [\LA_4, \FA_4]$ in 2 results in 
$\sublist{L}{1}{2} = [\LA_4, \FA_4^\START]$ and $\sublist{L}{2}{2} = [\STOP]$,
where $\FA_4^\START$ is the second note, tagged as the start of a shared node, 
%and $\mathsf{\scriptstyle STOP}$ is a special symbol representing the continuation or stop of this sharing.
and $\dur(\sublist{L}{1}{2}) = \dur(\sublist{L}{2}{2}) = \frac{1}{2}$.
\endex
\end{example}

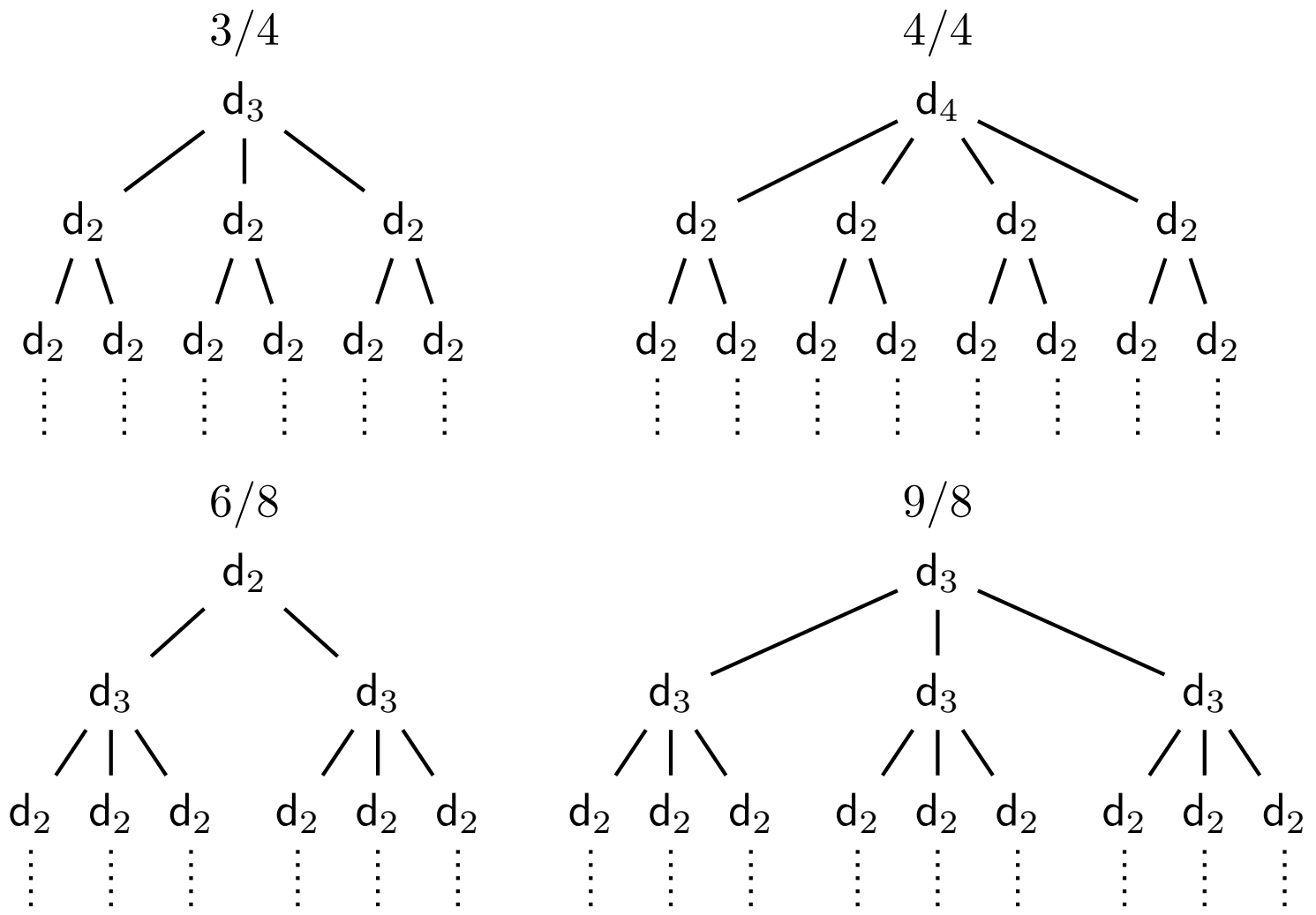
\begin{figure}
\begin{center}
\begin{tabular}{cc}
3/4 & 4/4\\
\begin{tikzpicture}[baseline,-,thick]
\tikzstyle{level 1}=[level distance=9mm,sibling distance=12mm]
\tikzstyle{level 2}=[level distance=9mm,sibling distance=6mm]
\tikzstyle{level 3}=[level distance=9mm,sibling distance=5mm]
\node {$\div_3$} 
	child { node {$\div_2$} 
		child { node {$\div_2$} child { node {$\ $} edge from parent [dotted]}}
		child { node {$\div_2$} child { node {$\ $} edge from parent [dotted]}}}
	child { node {$\div_2$} 
		child { node {$\div_2$} child { node {$\ $} edge from parent [dotted]}}
		child { node {$\div_2$} child { node {$\ $} edge from parent [dotted]}}}
	child { node {$\div_2$} 
		child { node {$\div_2$} child { node {$\ $} edge from parent [dotted]}}
		child { node {$\div_2$} child { node {$\ $} edge from parent [dotted]}}};
\end{tikzpicture}
&
\begin{tikzpicture}[baseline,-,thick]
\tikzstyle{level 1}=[level distance=9mm,sibling distance=12mm]
\tikzstyle{level 2}=[level distance=9mm,sibling distance=6mm]
\tikzstyle{level 3}=[level distance=9mm,sibling distance=5mm]
\node {$\div_4$} 
	child { node {$\div_2$} 
		child { node {$\div_2$} child { node {$\ $} edge from parent [dotted]}}
		child { node {$\div_2$} child { node {$\ $} edge from parent [dotted]}}}
	child { node {$\div_2$} 
		child { node {$\div_2$} child { node {$\ $} edge from parent [dotted]}}
		child { node {$\div_2$} child { node {$\ $} edge from parent [dotted]}}}
	child { node {$\div_2$} 
		child { node {$\div_2$} child { node {$\ $} edge from parent [dotted]}}
		child { node {$\div_2$} child { node {$\ $} edge from parent [dotted]}}}
	child { node {$\div_2$} 
		child { node {$\div_2$} child { node {$\ $} edge from parent [dotted]}}
		child { node {$\div_2$} child { node {$\ $} edge from parent [dotted]}}};
\end{tikzpicture}
\\
6/8 & 9/8\\
\begin{tikzpicture}[baseline,-,thick]
\tikzstyle{level 1}=[level distance=9mm,sibling distance=20mm]
\tikzstyle{level 2}=[level distance=9mm,sibling distance=6mm]
\tikzstyle{level 3}=[level distance=9mm,sibling distance=5mm]
\node {$\div_2$} 
	child { node {$\div_3$} 
		child { node {$\div_2$} child { node {$\ $} edge from parent [dotted]}}
		child { node {$\div_2$} child { node {$\ $} edge from parent [dotted]}}
		child { node {$\div_2$} child { node {$\ $} edge from parent [dotted]}}}
	child { node {$\div_3$} 
		child { node {$\div_2$} child { node {$\ $} edge from parent [dotted]}}
		child { node {$\div_2$} child { node {$\ $} edge from parent [dotted]}}
		child { node {$\div_2$} child { node {$\ $} edge from parent [dotted]}}};
\end{tikzpicture}
&
\begin{tikzpicture}[baseline,-,thick]
\tikzstyle{level 1}=[level distance=9mm,sibling distance=20 mm]
\tikzstyle{level 2}=[level distance=9mm,sibling distance=6mm]
\tikzstyle{level 3}=[level distance=9mm,sibling distance=5mm]
\node {$\div_3$} 
	child { node {$\div_3$} 
		child { node {$\div_2$} child { node {$\ $} edge from parent [dotted]}}
		child { node {$\div_2$} child { node {$\ $} edge from parent [dotted]}}
		child { node {$\div_2$} child { node {$\ $} edge from parent [dotted]}}}
	child { node {$\div_3$} 
		child { node {$\div_2$} child { node {$\ $} edge from parent [dotted]}}
		child { node {$\div_2$} child { node {$\ $} edge from parent [dotted]}}
		child { node {$\div_2$} child { node {$\ $} edge from parent [dotted]}}}
	child { node {$\div_3$} 
		child { node {$\div_2$} child { node {$\ $} edge from parent [dotted]}}
		child { node {$\div_2$} child { node {$\ $} edge from parent [dotted]}}
		child { node {$\div_2$} child { node {$\ $} edge from parent [dotted]}}};
\end{tikzpicture}
\end{tabular}
\end{center}
%\caption{TSM tree schemas for some Time Signatures.}
\caption{Division Schematas associated with some Time Signatures.}
\label{fig:timesig}
\end{figure}

%cast such input into a TSM dag,
The values $n$ for recursive divisions of lists are defined 
by a structure called \emph{Division Schema} (DS),
which is an infinite list of non-null natural numbers.
%Intuitively, such a list describes the expected division at each level of a TSM dag. 
It can be defined from a time signature (TS), with the number of beats in a measure, 
then the number of sub-beats \etc.
\begin{example}\label{ex:DS}
The DS associated to the TS 2/4 is $[2, 2,\ldots]$,
with a tailing sublist containing only 2's,
for 3/4 or 3/8, it is $[3, 2,\ldots]$,
for 4/4, $[4, 2,\ldots]$,
for 6/8, $[2, 3, 2,\ldots]$,
for 9/8, $[3, 3, 2,\ldots]$.
for 12/8, $[4, 3, 2,\ldots]$, \etc.
\endex
\end{example}
\noindent
%In the following, we write $2^\omega$ for a DS containing only 2's.
%%At every level of DS $D$, 
Intuitively, the DS describes the recursive natural divisions of time 
(and therefore of lists of events)
associated to a TS. Some examples are depicted in Figure~\ref{fig:timesig}.
The only possibility to \emph{escape} the divisions defined by a DS $D$ % for a given TS
is the presence in the score, at some level, of a \emph{tuplet} of arity $p$ different from the one found in $D$.
%% by embedding the elements in 
In this case, we switch to a new DS $[p, 2, 2, \ldots]$ for the next levels of the TSM dag in construction.

% !TEX root = TSM.tex

We show now formally how to associate recursively a TSM dag to a given score represented by a nested list as above.
%with one list $L$ in the above hierarchy.
%Every list in this hierarchy is associated with a duration, %expressed as a number of bars in $\mathbb{Q}$.
%that may be smaller than the sum of the durations of its elements. 
%
The dag corresponding to a score with $n$ bars, 
represented by the list of lists 
$L = [L_1, \ldots, L_n]$, where each $L_i$ is the bar number~$i$, is:
\[ 
%\llbracket L \rrbracket = 
\Bar\bigl(\llbracket L_1  \rrbracket_{D_1}, \ldots, 
        \Bar(\llbracket L_n  \rrbracket_{D_n}, \dBar)\bigr)
\]
where $D_i$ is the DS associated with the time signature of bar $i$, 
and $\llbracket L_i \rrbracket_{D_i}$ 
is the TSM dag associated to~$L_i$ and the DS~$D_i$, 
as defined below.

\noindent 
For one bar containing $k$ voices, $L = [L_1, \ldots, L_k]$, we have:
\[ 
\llbracket L \rrbracket_{D} = 
\Fork\bigl(\llbracket L_1  \rrbracket_{D}, \ldots, \llbracket L_k  \rrbracket_{D}\bigr).
\]

\noindent 
For the next levels, we pursue the dag construction 
either by building leaves (terminal cases) or by dividing the lists.
Moreover, during this construction, we have a special treatment of events and lists tagged with $\START$, 
with the creation of shared nodes, 
using a stack of nodes $\Gamma$, initially empty.

\medskip\noindent 
For a list $L$ and a DS $D = hD'$ ($h \in \mathbb{N}$), 
the TSM dag $\llbracket L \rrbracket_D$ is: %is defined recursively as:
\begin{itemize}
\item $\Note$ (with appropriate attributes) if $L$ is a singleton list containing only one note
      not tied to the previous one,
\item $\Tie$ if $L$ is a singleton list containing only one note tied to the previous one,
\item $\Deco(\Note, \Note)$, or
	  $\Deco(\Div_n(\Note,\ldots,\Note), \Note)$ 
	  if $L$ contains one (resp. $n > 1$) grace notes followed by one note, 
	  and $\iDeco(\Note, ...)$ if the order is inverse,
\item $\Rest$ if $L$ is a singleton list containing only one rest,
\item $\Chord(x_1,\ldots, x_n)$, 
      where each $x_i$ is either $\Note$ or $\Tie$, 
      if $L$ is a singleton list containing only one chord with $n$ notes,
\item constructions of decorated chord similar to the case of decorated notes,
\item the top node of $\Gamma$ if $L$ is a singleton list containing only a $\CONT$ or $\STOP$ symbol, 
	  and we pop the top node of $\Gamma$ in the case of a $\STOP$ symbol,
\item $\Div_p\bigl(\llbracket \sublist{L'}{1}{p} \rrbracket_{2^\omega}, \ldots, \llbracket \sublist{L'}{p}{p} \rrbracket_{2^\omega}\bigr)$
      if $L$ is a singleton list containing only a nested list $L'$ corresponding to a tuplet of arity $p$, 
	  where $2^\omega$ is a DS containing only 2's,
\item $\Div_h\bigl(\llbracket \sublist{L}{1}{h} \rrbracket_{D'}, \ldots, \llbracket \sublist{L}{h}{h} \rrbracket_{D'}\bigr)$ otherwise.
\end{itemize}
Moreover, 
in the above cases 1 to 6 and 8,
if $L$ is a list containing either a single event or a single list (tuplet) tagged with $\START$, 
we push the corresponding node, just created, onto $\Gamma$.

\begin{example}\label{ex:import1}
Let us come back to the 3/4 bar in the right column of Figure~\ref{ex:div1},
and its representation as a list $L$ described in Example~\ref{ex:nestedlist}
(we omit the explicit durations in this example).
%The list representing the content of this bar is 
%\[ L = [\FA_5, \tuplet{3}{\FA_5, \SOL_5, \LA_5}, \SOL_5, \MI_5, \RE_5, \DO_5  ], \]
%where the notes in the score are represented by their name and octave number. 
%The nested list $\tuplet{3}{\FA_5, \SOL_5, \LA_5}$ 
%represents the tuplet of arity 3, 
%and $\RE_5$ is a grace note that has duration 0.
The DS for this bar is $D = [3, 2 \ldots]$, see Example~\ref{ex:DS}.

\noindent 
The TSM dag $\llbracket L \rrbracket_D$, depicted in Figure~\ref{fig:div1},
is build in the following steps:
\[
\begin{array}{rcl}
\llbracket L \rrbracket_D & = & \Div_3\bigl( \llbracket \sublist{L}{1}{3} \rrbracket_{2^\omega},  
                                             \llbracket \sublist{L}{2}{3} \rrbracket_{2^\omega},
                                             \llbracket \sublist{L}{3}{3} \rrbracket_{2^\omega}\bigr)\\
 & = & \Div_3\bigl( \llbracket \FA_5, \tuplet{3}{\FA_5, \SOL_5, \LA_5} \rrbracket_{2^\omega},  
                    \llbracket \SOL_5, \MI_5 \rrbracket_{2^\omega},
                    \llbracket \RE_5, \DO_5 \rrbracket_{2^\omega}\bigr)\\
 & = & \Div_3\bigl( \Div_2( \llbracket \FA_5 \rrbracket_{2^\omega}, \llbracket \tuplet{3}{\FA_5, \SOL_5, \LA_5} \rrbracket_{2^\omega}),
                    \llbracket \SOL_5, \MI_5 \rrbracket_{2^\omega},
                    \llbracket \RE_5, \DO_5 \rrbracket_{2^\omega}\bigr)\\
 & = & \Div_3\bigl( \Div_2( \FA_5, \llbracket \tuplet{3}{\FA_5, \SOL_5, \LA_5} \rrbracket_{2^\omega}),
                    \llbracket \SOL_5, \MI_5 \rrbracket_{2^\omega},
                    \llbracket \RE_5, \DO_5 \rrbracket_{2^\omega}\bigr)\\
 & = & \Div_3\bigl( \Div_2( \FA_5, \Div_3(\llbracket\FA_5\rrbracket_{2^\omega}, \llbracket\SOL_5\rrbracket_{2^\omega}, \llbracket \LA_5 \rrbracket_{2^\omega})),
                    \llbracket \SOL_5, \MI_5 \rrbracket_{2^\omega},
                    \llbracket \RE_5, \DO_5 \rrbracket_{2^\omega}\bigr)\\
 & = & \Div_3\bigl( \Div_2( \FA_5, \Div_3(\FA_5, \SOL_5, \LA_5)),
                    \llbracket \SOL_5, \MI_5 \rrbracket_{2^\omega},
                    \llbracket \RE_5, \DO_5 \rrbracket_{2^\omega}\bigr)\\
 & = & \Div_3\bigl( \Div_2( \FA_5, \Div_3(\FA_5, \SOL_5, \LA_5)),
                    \Div_2(\llbracket \SOL_5\rrbracket_{2^\omega}, \llbracket\MI_5\rrbracket_{2^\omega}),
                    \llbracket \RE_5, \DO_5 \rrbracket_{2^\omega}\bigr)\\
 & = & \Div_3\bigl( \Div_2( \FA_5, \Div_3(\FA_5, \SOL_5, \LA_5)),
                    \Div_2(\SOL_5, \MI_5),
                    \llbracket \RE_5, \DO_5 \rrbracket_{2^\omega}\bigr)\\
 & = & \Div_3\bigl( \Div_2( \FA_5, \Div_3(\FA_5, \SOL_5, \LA_5)),
                    \Div_2(\SOL_5, \MI_5),
                    \Deco(\RE_5, \DO_5)\bigr)\\
\end{array} 
\]
\endex
\end{example}
\noindent
In the following example, we present a case study of construction of a TSM graph
containing a shared leaf, using a stack $\Gamma$.
\begin{example}\label{ex:import2}
Let us come back to Example~\ref{ex:import1},
with the first bar in Figure~\ref{fig:shared},
of content $L = [\LA_4, \FA_4]$ 
%($N_1$ and $N_2$ are notes $\LA_4$ and $\FA_4$ 
%(the two notes have respective durations~$\frac{1}{4}$ and~$\frac{3}{4}$ of a bar)
and a time signature 2/4, 
with an associated DS $D = 2^\omega$.

\noindent 
The TSM dag $\llbracket L \rrbracket_D$ in the first column of Figure~\ref{fig:shared},
is build as follows: % It holds that:
%(initially $\Gamma$ is empty):
\[
\begin{array}{rcll}
\llbracket L \rrbracket_D & = & \Div_2\bigl( \llbracket \sublist{L}{1}{2} \rrbracket_{2^\omega},  \sublist{L}{2}{2} \rrbracket_{2^\omega}\bigr) 
                              & \Gamma = \emptyset \\
  & = & \Div_2\bigl( \llbracket \LA_4, \FA_4^\START \rrbracket_{2^\omega}, 
                     \llbracket\STOP \rrbracket_{2^\omega}\bigr)\\
  & = & \Div_2\bigl( \Div_2(\llbracket \LA_4 \rrbracket_{2^\omega}, \llbracket \FA_4^\START \rrbracket_{2^\omega}), 
                     \llbracket\STOP \rrbracket_{2^\omega}\bigr)\\
  & = & \Div_2\bigl( \Div_2(\LA_4, \llbracket \FA_4^\START \rrbracket_{2^\omega}), 
                     \llbracket\STOP \rrbracket_{2^\omega}\bigr)\\
  & = & \Div_2\bigl( \Div_2(\LA_4, \FA_4), 
                     \llbracket\STOP \rrbracket_{2^\omega}\bigr) 
      & \Gamma = [\FA_4] \\
  & = & \Div_2\bigl( \Div_2(\LA_4, \FA_4^{v_1, v_0}), \FA_4^{v_1, v_0}\bigr) 
      & \Gamma = \emptyset \\
\end{array}
\]
The leaf labeled $\FA_4$, created in step 4, is pushed onto the stack $\Gamma$,
due to the $\START$ tag.
Then, on the last line, this leaf is popped from the stack and becomes a shared node $\FA_4^{v_1, v_0}$,
with two incoming nodes:
$v_0$, the root of the DAG, and~$v_1$, which is the first outgoing node from $v_0$.
\endex
\end{example}
We conclude with a slightly more complex example,
describing the construction of a TSM dag with a shared tuplet node,
in the case of a score containing a ratio notation.
\begin{example}\label{ex:import3}
Let us consider again the Ferneyhough example 
in the last column of Figure~\ref{fig:ratios}, 
with a tuplet labeled $3:2$, 
and with nested shared leaf and triplet.
The content of this 3/8 bar is represented by the list 
\[ L = [ \tuplet{3}{N_1, \tuplet{3}{N_2, N_3, N_4}}, R] \] 
with durations 
$\frac{4}{9}$ for note $N_1$, 
$\frac{2}{27}$ for each of $N_2$, $N_3$, $N_4$, 
and~$\frac{1}{3}$ for the rest $R$.
The DS for the bar is $D = [3, 2,\ldots]$, see Example~\ref{ex:DS}.
%It holds that:
\[
\begin{array}{rcl}
\llbracket L \rrbracket_D
 & = & \Div_3\bigl( \bigl\llbracket\; \tuplet{3}{N_1, \tuplet{3}{N_2, N_3, N_4}}^\START \rrbracket_{2^\omega}, 
                    \llbracket \STOP \rrbracket_{2^\omega}, \llbracket R \rrbracket_{2^\omega}\bigr)\\
 & = & \Div_3\bigl( \Div^*_3\bigl( \llbracket N_1^\START \rrbracket_{2^\omega}, \llbracket\STOP\rrbracket_{2^\omega}, \llbracket\tuplet{3}{N_2, N_3, N_4}\rrbracket_{2^\omega} \bigr), 
                    \llbracket \STOP \rrbracket_{2^\omega}, \llbracket R \rrbracket_{2^\omega}\bigr)\\
        \multicolumn{3}{r}{\Gamma = [\Div^*_3]}\\
 & = & \Div_3\bigl( \Div^*_3\bigl( \Note_1, \llbracket\STOP\rrbracket_{2^\omega}, \llbracket\tuplet{3}{N_2, N_3, N_4}\rrbracket_{2^\omega} \bigr), 
                    \llbracket \STOP \rrbracket_{2^\omega}, \llbracket R \rrbracket_{2^\omega}\bigr)\\
        \multicolumn{3}{r}{\Gamma = [\Div^*_3, \Note_1]}\\
 & = & \Div_3\bigl( \Div_3^*\bigl( \Note_1^{\ell_1}, \Note_1^{\ell_1}, \llbracket\tuplet{3}{N_2, N_3, N_4}\rrbracket_{2^\omega} \bigr), 
                    \llbracket \STOP \rrbracket_{2^\omega}, \llbracket R \rrbracket_{2^\omega}\bigr)\\
        \multicolumn{3}{r}{\Gamma = [\Div^*_3]}\\
 & = & \Div_3\bigl( \Div^*_3\bigl( \Note_1^{\ell_1}, \Note_1^{\ell_1}, \Div_3(\llbracket N_2\rrbracket_{2^\omega}, \llbracket N_3\rrbracket_{2^\omega}, \llbracket N_4\rrbracket_{2^\omega}) \bigr), 
                    \llbracket \STOP \rrbracket_{2^\omega}, \llbracket R \rrbracket_{2^\omega}\bigr)\\
 & = & \Div_3\bigl( \Div^*_3\bigl( \Note_1^{\ell_1}, \Note_1^{\ell_1}, \Div_3(\Note_2, \Note_3, \Note_4) \bigr), 
                    \llbracket \STOP \rrbracket_{2^\omega}, \llbracket R \rrbracket_{2^\omega}\bigr)\\
 & = & \Div_3\bigl( \Div_3^{\ell_0}\bigl( \Note_1^{\ell_1}, \Note_1^{\ell_1}, \Div_3(\Note_2, \Note_3, \Note_4) \bigr), 
                    \Div_3^{\ell_0}(\ldots), \llbracket R \rrbracket_{2^\omega}\bigr)\\
        \multicolumn{3}{r}{\Gamma = \emptyset}\\
 & = & \Div_3\bigl( \Div_3^{\ell_0}\bigl( \Note_1^{\ell_1}, \Note_1^{\ell_1}, \Div_3(\Note_2, \Note_3, \Note_4) \bigr), 
                    \Div_3^{\ell_0}(\ldots), \Rest \bigr)\\
\end{array}
\]
where the lists of incoming nodes in superscripts are 
$\ell_0 = \< v_0, v_0>$, $v_0$ being the root of the dag, and
$\ell_1 = \< v_1, v_0>$, $v_1$ being the first outgoing node of $v_0$. 

\noindent
We mark the second node labeled $\Div_3$ with a $*$ to distinguish it from the root node,
which is also labeled $\Div_3$.
\endex
\end{example}

% Figure~\ref{fig:timesig} \florent{schemas ot TS}

\subsection{Piano-Roll Semantics} \label{sec:piano-roll}
In this section, we present the interpretation of a TSM dag,
as defined in section~\ref{sec:model},
as a set of events similar to the commonly used representation
of MIDI data known as the \emph{piano roll}, \eg~\cite{Muller15FMP}.
This can be viewed as a projection of the TSM dag into a
simplified, unstructured, representation,
which can be used, for example, to compare two TSM dags in terms
of their basic musical content (\textit{what you will hear}),
without taking into account the deep structure of the score.
To this end, we consider \emph{events} that are triplets consisting of the following components:
\begin{itemize}
\item a start date $\tau\in \mathbb{Q}^+$ (\emph{onset}), 
\item an end date $\tau' \in \mathbb{Q}^+ \cup \{ +\infty \}$ (\emph{offset}), 
\item a pitch value $p$. % and velocity
%\item $\bar{k}$ is a vector of pitch values, of length at least 1. % and velocity
\end{itemize}
Every event can be left-open or left-closed, in a sense made clear below.
%In the first case we start it with a left parenthesis $\rangle$,  
%and in the second with a left parenthesis $\langle$.
% and it can also be right-open or right-closed.
%
Given a TSM dag $\tsmdag$, let us compute the time intervals of all nodes and edges of $\tsmdag$, 
using the operational semantics of labels of $\Alphabet$ 
defined in Section~\ref{sec:operators},
and let $P_d$ be a set containing:
\begin{itemize}
\item one left-closed event, denoted by $\langle \tau, \tau', p \rangle$ for each 
	leaf node of $\tsmdag$ labeled with $\Note$, with a pitch attribute $p$, 
	and an associated time interval $[\tau, \tau'[$;
\item one left-open event denoted by $\rangle \tau, \tau', p \rangle$ for each 
	leaf node of $\tsmdag$ labeled with $\Tie$, with a pitch attribute $p$, 
	and an associated time interval $[\tau, \tau'[$.
\end{itemize}
The leaf nodes labelled with $\Rest$ are ignored during this process.
Next, we merge in $P_d$ 
every two events of the form
$\langle \tau, \tau', p \rangle$ and $\rangle \tau', \tau'', p \rangle$
into one single left-closed event $\langle \tau, \tau'', p \rangle$,
and every two events of the form
$\rangle \tau, \tau', p \rangle$ and $\rangle \tau', \tau'', p \rangle$
into one single left-open event $\rangle \tau, \tau'', p \rangle$.
In both cases, the second event $\rangle \tau', \tau'', p \rangle$ is a continuation of the first.
We repeat this process until saturation is reached and call the resulting set~$R_d$.
If~$R_d$ contains only left-closed events,
this set is considered the “piano roll” semantics of $\tsmdag$.
Otherwise, when $R_d$ contains at least one pending left-open event,
$\tsmdag$ is considered ill-structured.
\florent{syntactic characterization?}

Unlike the standard practice in \emph{“piano roll”} representations of MIDI data,
the events we use here do not include a velocity component.
Such a component could be extracted from the dynamic tags associated with the nodes,
but that question is not relevant to this paper.

%%%%%%%%%%%%%%%%%%%%%%%%%%%%%%%%%%%%%%%%%%%%%%%%%%
%% Rewriting
%%%%%%%%%%%%%%%%%%%%%%%%%%%%%%%%%%%%%%%%%%%%%%%%%%
\section{Score Transformation by Rewriting} 
\label{sec:transformations}\label{sec:transformation}\label{sec:rewriting}\label{sec:TRS}
We propose in this section some rules for transforming TSM dags
while preserving their piano roll semantics.
These rewrite rules perform the replacement of a pattern by another one. 
They are extensions of classical rules of Term Rewriting Systems~\cite{DershowitzJouannaud90,Terese03TRS},
with features for handling nodes with multiple incoming edges.
This approach is motivated by musical considerations, 
and can be used in order to transform, simplify or normalize representation of scores, in various applications.

Let us first introduce some notations and definitions that will be used in the sequel.
The set of \emph{descendants} (resp. \emph{strict descendants}) of a node $v$ in a TSM dag $\tsmdag$, 
denoted by $\descendants(v)$ (resp. $\sdescendants(v)$),
is the set of nodes $v'$ such that there exists a path from $v$ to $v'$ in $\tsmdag$ 
(resp. a path of non-null length).
The \emph{subdag} of~$\tsmdag$ at a node $v$, denoted by $\tsmdag|_v$,
is the subgraph of $\tsmdag$ induced by the set of descendants of $v$:
its set of nodes is $\descendants(v)$ and its set of edges 
is the set of edges of $\tsmdag$ whose sources and targets are both in $\descendants(v)$.
%that involve at least one node in $\descendants(v)$.
The node $v$ is called the \emph{top} of the subdag $\tsmdag|_v$.
%Note that $\tsmdag|_v$ is not necessarily a TSM dag, since it may contain nodes with incoming edges from outside the subdag.
The set of edges of $\tsmdag$ with a target in $\descendants(v)$ and a source outside $\descendants(v)$
is denoted by $\dincoming(v)$. % $\incoming(\tsmdag|_v)$
%It includes in particular $\incoming(v)$ as a subset %(when $v$ is not the root of $\tsmdag$), 
It holds that $\incoming(v) \subseteq \dincoming(v)$,
and $\incoming(v) \neq  \dincoming(v)$ % but may also include other edges 
when some nodes in $\sdescendants(v)$ are shared with nodes outside $\descendants(v)$.
Somehow, $\dincoming(v)$ is the connexion between the subdag $\tsmdag|_v$ and the rest of $\tsmdag$,
and we shall take care of it when replacing $\tsmdag|_v$ by another dag in a transformation.

\begin{example}
Let $\tsmdag_3$ be the third TSM dag in Figure~\ref{fig:shared}, 
and let us call $v_0$ its root node (also labelled with $\Div_2$), 
and $v_1$, $v_2$ the left and right nodes outgoing from $v_0$ (labelled with $\Div_2$), 
and let $v_\LA$, $v_\FA$, $v_\SOL$ be the leaf nodes labeled with notes.
The subdag of $\tsmdag_3$ at $v_1$ has a node set 
$\descendants(v_1) = \{ v_1, v_\LA, v_\FA \}$
and the two edges $\< v_1, v_\LA>$, $\<v_1, v_\FA>$.
The set $\dincoming(v_1)$ is $\{ \< v_0, v_1>, \< v_2, v_\FA>\}$.
\endex
\end{example}

We use below, for presentation purposes, 
parenthesized \emph{serializations} of TSM dags, using label names.
%In order to make clear the 
For a node $v$ of $\tsmdag$, the serialization of $\tsmdag|_v$ 
shall be denoted by $a^\ell(s_1,\ldots, s_n)$, where 
$a = \lab(v)$, 
$\ell = \incoming(v) = \< u_1,\ldots, u_p>$
($u_1, \ldots, u_p$ are nodes),
$n$ is the out-degree of $v$ (the parentheses are omitted when $n=0$),
$\outgoing(v) = \< v_1,\ldots, v_n>$
($v_1, \ldots, v_n$ are nodes),
and for all $1 \leq i \leq n$, $s_i$ is the linearization of $\tsmdag|_{v_i}$.
For the sake of simplicity, $\ell$ may be omitted when its length~$p$ is $0$ or $1$.

\begin{example}\label{ex:serial1}
For instance, the serialization of the first TSM dag of Figure~\ref{fig:shared}
is $\Div_2(\Div_2(\LA_4, \FA_4^{\<v_1, v_0>}), \FA_4^{\<v_1, v_0>})$, 
where $v_0$ is the root of the dag (labeled with $\Div_2$),
and $v_1$ is the (left) descendant of $v_0$, also labeled with $\Div_2$. 
The subdag $\tsmdag|_{v_1}$ is $\Div_2(\LA_4, \FA_4^{\<v_1, v_0>})$, and 
$\dincoming(v_1)$ contains two edges:
$\< v_0, v_1>$ and $\< v_0, v_\FA>$, where $v_\FA$ is the node labeled with $\FA_4$.
\endex
\end{example}

\begin{example}\label{ex:serial3}
The serialization of the third TSM dag of Figure~\ref{fig:shared}
is $\Div_2\bigl(\Div_2(\LA_4, \FA_4^{\<v_1, v_2>}), \Div_2(\FA_4^{\<v_1, v_2>}, \SOL_4)\bigr)$, 
where $v_0$ is the root of this dag (labeled with $\Div_2$),
and $\outgoing(v_0) = \< v_1, v_2>$.
The subdag $\tsmdag|_{v_1}$ is $\Div_2(\LA_4, \FA_4^{\<v_1, v_2>})$, and 
$\dincoming(v_1)$ contains two edges:
$\< v_0, v_1>$ and $\< v_2, v_\FA>$, where $v_\FA$ is the node labeled with $\FA_4$.
\endex
\end{example}

The transformation rules presented in the next sections 
have the form of oriented equations 
whose left-hand and right-hand sides are serializations
that can contain variables: 
\[
a^{\ell_0}(a_1^{\ell_1}(\bar{s}_1), \ldots, a_n^{\ell_n}(\bar{s}_n)) \to b^\ell(r_1, \ldots, r_n)
\]
where $n = \outgoing(a_i) \geq 0$ 
and for $1 \leq i \leq n$, $\bar{s}_i = s_{i,1},\ldots, s_{i,k_i}$, 
with $k_i = \outgoing(a_i) \geq 0$.
In particular, the superscripts $\ell_0,\ldots, \ell_n$
are variables representing sequences of incoming nodes.
The application of such a rule replaces, in a TSM dag~$\tsmdag$,
a subdag~$\tsmdag|_v$ at a node~$v$ whose serialization
matches the left hand side (\emph{lhs}) $a^{\ell_0}(\ldots)$, 
by a graph corresponding the to right hand side (\emph{rhs}) $b^{\ell}(\ldots)$.
We describe, for each rule,
the sequence $\ell$ in term of $\ell_0, \ldots, \ell_n$.
This $\ell$ is the sequence of incoming nodes of 
the top (labeled $b$) of the subdag obtained from the rhs, after replacement. 
Following the convention for the serializations, 
the omission of one of these variables means that the length of the corresponding sequence must be $0$ or $1$,
and, implicitly, when $\ell_0$ is omitted, $\ell = \ell_0$. 

\medskip\noindent
Section~\ref{sec:trs-simplification} propose some rules for simplifying (compress) TSM dags, 
or on the opposite to expand them.
The rules of Section~\ref{sec:trs-permutation} permute some inner symbols in trees,
and those of Section~\ref{sec:rew-tieshare} deal with the particular case of shared nodes.
We can show that all rules of this section
%Sections~\ref{sec:trs-simplification}, \ref{sec:trs-permutation}, \ref{sec:rew-tieshare}
preserve the piano-roll semantics.

\subsection{Simplification Rules}\label{sec:trs-simplification}
Unlike notes, successive rests are always summed up implicitly.
Following this principle, we can merge subdivisions of rests,
with the replacement by $\Rest$ of patterns of the form $\Tuplet_2(\Rest, \Rest)$, 
$\Tuplet_3(\Rest, \Rest, \Rest)$, \etc, with the following rules, for all $n > 1$:
\begin{equation}
\Tuplet_n^{\ell_0}(\Rest^{\ell_1},\ldots, \Rest^{\ell_n}) \to \Rest^{\ell} 
\label{eq:norm-rest}
\end{equation}
with $\ell = \ell_0 \cup \ell_1 \setminus \{ v_0 \} \cup \ldots \cup \ell_n \setminus \{ v_0 \}$, 
where $v_0$ is the top node of the lhs, labeled with $\Tuplet_n$, and
$\< v_1, \ldots, v_n > = \outgoing(v_0)$.

\noindent
On the other hand, we may want the artificially divide a rest into smaller rests, 
to help out some other processing (some examples follow in Section~\ref{sec:chordification}), 
by application of the above replacements in reverse direction, 
with the following rules, for all $n > 1$:
\begin{equation}\tag{\ref*{eq:norm-rest}'}
\Rest^{\ell} \to \Tuplet_n^{\ell}(\Rest,\ldots, \Rest)
\label{eq:split-rest}
\end{equation}

\medskip\noindent
Similarly, according to the semantics of the $\Tie$ symbols, 
we can simplify fully tied tuplets with rewrite rules such as: 
$\Tuplet_2(\Note, \Tie) \to \Note$, $\Tuplet_3(\Note, \Tie, \Tie) \to \Note$, \etc,
and also 
$\Tuplet_2(\Tie, \Tie) \to \Tie$, $\Tuplet_3(\Tie, \Tie, \Tie) \to \Tie$, \emph{etc.}
We generalize them into the following rules, for all $n > 1$:
\begin{equation}
\Tuplet_n^{\ell_0}(x^{\ell_1}, \Tie^{\ell_2}, \ldots,\Tie^{\ell_n}) \to x^{\ell}
\label{eq:norm-tie}%\label{eq:norm-note}
\end{equation}
where $x$ is $\Tie$ or $\Note$, and $\ell$ is like in \eqref{eq:norm-rest}.

\noindent
And for the reverse direction, we have, for all $n > 1$:
\begin{equation}\tag{\ref*{eq:norm-tie}'}
x^{\ell} \to \Tuplet_n^{\ell}(x, \Tie, \ldots, \Tie)
\label{eq:split-tie}
\end{equation}

\noindent
We generalize \eqref{eq:norm-tie} and \eqref{eq:split-tie} to chords as follows, for all $n > 1$ and $m > 1$:
\begin{equation}
\Tuplet_n^{\ell_0}(\Chord_m^{\ell_1}(x_1, \ldots, x_m), c_2, \ldots, c_n) \to \Chord_m^{\ell}(x_1, \ldots, x_m)
\label{eq:norm-chordcont}
\end{equation}
where for all $i$ such that $2 \leq i \leq m$, $x_i$ is $\Tie$ or $\Note$,
for all $j$ such that $2 \leq j \leq m$, $c_j = \Chord_m^{\ell_j}(\Tie,\ldots,\Tie)$,
and $\ell$ is like in \eqref{eq:norm-rest}.

\noindent
And for the reverse direction, for all $n > 1$ and $m > 1$:
\begin{equation}\tag{\ref*{eq:norm-chordcont}'}
\Chord_m^{\ell}(x_1, \ldots, x_m) \to \Tuplet_n^{\ell}(\Chord_m(x_1, \ldots, x_m), c_2, \ldots, c_n)
\label{eq:split-chordcont}
\end{equation}
where %$c_1 = \Chord_m(x_1, \ldots, x_m)$ and 
for all $2 \leq j \leq m$, $c_j = \Chord_m(\Tie,\ldots,\Tie)$.

% \noindent
% Finally, the following similar equations hold for the case of chords, for $n > 1$:
% \begin{equation}
% \Tuplet_n(x, \ChordCont, \ldots, \ChordCont) = x
% \label{eq:norm-chord}
% \end{equation}
% where $x = \Chord(x_1, \ldots, x_n)$ or $x = \ChordCont$.

In order to keep the above rule schemas finite, 
we shall fix an upper bound for $n$ (and $m$ in \eqref{eq:norm-chordcont}, \eqref{eq:split-chordcont}), 
depending on the context, see the discussion on that point at the beginning of Section~\ref{sec:language}.

\subsection{Permutation Rules}\label{sec:trs-swap}\label{sec:trs-permutation}
In this section, we consider rules for swapping time operators. 
They allow to perform, by iterative application, important transformations on TSM dags.
The application of these rules is restricted to trees, \ie to TSM dags without shared nodes, 
and therefore, we omit the mention of incoming nodes in their expression.
Since all these rules can be applied in both directions, they are defined as unoriented equations.
%in two directions, for all $n \in \P_\Fork$:

The first set of rules permute bar splitting ($\Bar$ symbol) and voice creation ($\Fork$ symbol).
They can be used iteratively in order to transform a TSM dag
made of $n$ voices, each voice containing a sequence of bars
(a structure called \emph{partwise} in MusicXML settings~\cite{MusicXML}), 
into a TSM dag presented as a sequence of bars, each bar containing $n$ voices
(MusicXML \emph{timewise} structure), 
see both presentations in Figure~\ref{fig:partwise}. 
For all $n > 0$:
\begin{equation}
\Fork_n\bigl(\Bar(x_{1}, y_{1}),\ldots, \Bar(y_n, y_n)\bigr) = 
\Bar\bigl(\Fork_n(x_1, \ldots, x_n), \Fork_n(y_1, \ldots, y_n)\bigr)
\label{eq:forkbar}
\end{equation}
When applied in the right-to-left direction, \eqref{eq:forkbar}) can only
handle bars with the same number of voices $n$.
In order to consider bars with different numbers of voices, 
we can replace missing voices by rests. 

Some XLST stylesheets have been designed to enable convertions between partwise and timewise formats~\cite{MusicXML}.
In TSM, we push the idea a bit further with a switch between 
$\Fork$ symbols and general purpose time division symbols $\Tuplet_m$.
For all $n > 0$ and $m > 1$:
\begin{multline}
\Fork_n\bigl(\Tuplet_m(x_{1, 1},\ldots,x_{1, m}),\ldots, \Tuplet_m(x_{n, 1},\ldots, x_{n, m})\bigr) = \\
\Tuplet_m\bigl(\Fork_n(x_{1, 1}, x_{2, 1}, \ldots, x_{n, 1}),\ldots, \Fork_n(x_{1, m}, x_{2, m}, \ldots, x_{n, m})\bigr)
\label{eq:forkdiv}
\end{multline}
An application of rule \eqref{eq:forkdiv} is presented in Section~\ref{sec:chordification} 
for merging several voices into one.

\noindent
Finally, subdivision operators also commute between each other; for all $n, m > 1$:
such that $n < m$:
\begin{multline}
\Tuplet_n\bigl(\Tuplet_m(x_{1,1},\ldots,x_{1,m}),\ldots, \Tuplet_m(x_{n,1},\ldots,x_{n,m})\bigr) = \\
\Tuplet_m\bigl(\Tuplet_n(x_{1,1}, x_{2,1},\ldots, x_{n,1}),\ldots, 
                       \Tuplet_n(x_{1,m}, x_{2,m},\ldots,x_{n,m})\bigr)
\label{eq:divdiv}
\end{multline}

We present next a recursive procedure transforming any TSM tree $t$ without $\Fork$ or $\Bar$
into a TSM tree $s$ with a label $\Tuplet_n$ at top, and with the same piano-roll semantics as $t$.
This procedure involves the rule \eqref{eq:divdiv} and rules of Section~\ref{sec:trs-simplification}. 
% in order to ...

\begin{description}
\item If $t = \Note$ or $t = \Tie$, 
let $s = \Tuplet_n(t, \Tie, \ldots, \Tie)$.
It can be obtained from $t$ by application of \eqref{eq:split-tie}.
 
\item If $t = \Rest$, 
let $s = \Tuplet_n(t, \Rest, \ldots, \Rest)$.
It can be obtained from $t$ by application of \eqref{eq:split-rest}.

\item If $t = \Chord(t_1, \ldots, t_m)$,  
let $s = \Tuplet_n(t, c_2, \ldots, c_n)$ be obtained from $t$ by application of \eqref{eq:split-chordcont}.

\item If $t = \Tuplet_m(t_1, \ldots, t_m)$ with $m \neq n$,
(if $m = n$, then we are done!), 
we apply the transformation to the trees $t_1, \ldots, t_m$ in a row, 
for obtaining respectively $s_1 = \Tuplet_n(s_{1, 1}, \ldots, s_{1, n})$, \ldots, 
$s_m = \Tuplet_n(s_{m, 1}, \ldots, s_{m, n})$.
Then we let 
\( s = \Tuplet_n\bigl(\Tuplet_m(s_{1, 1}, \ldots, s_{m, 1}), \ldots,  \Tuplet_m(s_{1, n}, \ldots, s_{m, n})\bigr)\). 
It is obtained from $\Tuplet_m(s_1, \ldots, s_m)$
by one application of~\eqref{eq:divdiv}.
\end{description}

\subsection{Ties vs Node Sharing}\label{sec:rew-tie}\label{sec:rew-tieshare}
We have seen that in TSM it is possible, 
for the representation of a note's continuations, 
to choose between the label $\Tie$ and node sharing (for merging several symbols into one).
In this section, we propose some rewrite rules to 
transform one representation into the other.

The following rule (with parameter $i$) replaces some node sharing with a tie.
\begin{equation}
x^{\< u_1,\ldots, u_p>} \to x^{\< u_1,\ldots, u_i>}, \Tie^{\< u_{i+1},\ldots, u_p>}
\label{eq:sharedtie}
\end{equation}
where $x$ is $\Note$ or $\Tie$, 
$p > 1$ and $1 \leq i < p$. 
%and $\< u_1, \ldots, u_p>$ is the sequence of incoming nodes of the top node of the lhs.

\begin{figure}
\begin{center}
\begin{tikzpicture}
\matrix[column sep=0mm, row sep=3mm]
{
\node(la){$u_1$}; & \node{\ldots};  & \node(lb){$u_i$}; & \node(lc){$u_{i+1}$}; & \node{\ldots}; & \node(ld){$u_p$}; & \node{$\longrightarrow$}; & 
\node(ra){$u_1$}; & \node{\ldots};  & \node(rb){$u_i$}; & \node(rc){$u_{i+1}$}; & \node{\ldots}; & \node(rd){$u_p$}; \\
                  &                 & \node(lx)[xshift=6mm]{$x$};   &                       &                &                   &                       &
                  & \node(x){$x$};  &                   &                       & \node(tie){$\Tie$}; \\
};
\draw [-,thick] (la) -- (lx);
\draw [-,thick] (lb) -- (lx);
\draw [-,thick] (lc) -- (lx);
\draw [-,thick] (ld) -- (lx);
\draw [-,thick] (ra) -- (x);
\draw [-,thick] (rb) -- (x);
\draw [-,thick] (rc) -- (tie);
\draw [-,thick] (rd) -- (tie);
\end{tikzpicture}
\end{center}
\caption{Graph presentation of rule~\eqref{eq:sharedtie}.}
\label{fig:sharedtie}
\end{figure}
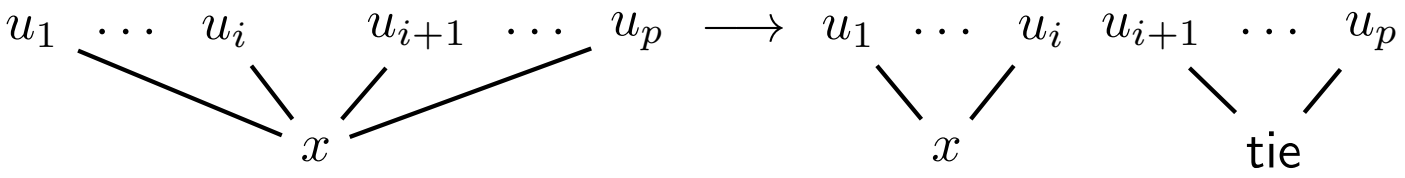

%The rhs of rule~\ref{eq:sharedtie} is actually not a serialization.
The rule~\ref{eq:sharedtie} applies to a node $v$ labeled with $x$ in a TSM dag $\tsmdag$, 
with $p$ incoming nodes $u_1, \ldots, u_p$, 
see Figure~\ref{fig:sharedtie}.
It adds a new node $v'$ labelled with $\Tie$ (representing a continuation of $v$), 
and replaces, for all $i+1 \leq j \leq p$,
the edge $\<u_{j}, v>$ with $\<u_{j}, v'>$.
%deletes the edges $\<u_{i+1}, v>, \ldots, \<u_{p}, v>$ 
%and add the edges $\<u_{i+1}, v'>, \ldots, \<u_{p}, v'>$, 

\begin{example}
Using rule~\ref{eq:sharedtie} 
with $x = \Note$, 
the two dags in the right column 
of Figure~\ref{fig:meter-trees}
(representation of an inappropriate notation, with too much sharing)
can be rewritten into their counterparts in the left column  
(preferable notation, less sharing).
\endex
\end{example}

\begin{figure}
\begin{center}
\begin{tabular}{ccc}
\includegraphics[height=9mm]{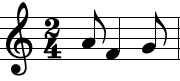} & & 
\includegraphics[height=9mm]{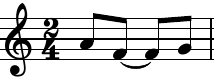}\\
\begin{tikzpicture} [baseline,-,thick]
\tikzstyle{level 1}=[level distance=9mm, sibling distance=12mm]
\tikzstyle{level 2}=[level distance=9mm, sibling distance=8mm]
\node {$\Div_2$}
	child { node {$\Div_2$} 
		child { node {$\LA_4$} }
		child[sibling distance=12mm] { node(share1) {$\FA_4$} } }
	child { node(share0) {$\Div_2$} 
		child { node {$\ $} edge from parent [draw=none] }
		child { node {$\SOL_4$} } };
\draw (share0) to (share1);
\end{tikzpicture}
&
$\to$ 
&
\begin{tikzpicture} [baseline,-,thick]
\tikzstyle{level 1}=[level distance=9mm, sibling distance=12mm]
\tikzstyle{level 2}=[level distance=9mm, sibling distance=6mm]
\node {$\Div_2$}
	child { node {$\Div_2$} 
		child { node {$\LA_4$} }
		child { node {$\FA_4$} } }
	child { node(share0) {$\Div_2$} 
		child { node {$\Tie$} }
		child { node {$\SOL_4$} } };
\end{tikzpicture}
\end{tabular}
\end{center}
\caption{Example of application of the rule~\eqref{eq:sharedtie}.}
\label{fig:exsharedtie}
\end{figure}

\begin{example}
Figure~\ref{fig:exsharedtie} shows another example of application of the rule~\ref{eq:sharedtie},  
to the third dag of Figure~\ref{fig:shared},  in order to replace one sharing of node $\FA_4$
by a new node labelled with $\Tie$.
The TSM dag obtained is actually a tree.
\endex
\end{example}

The shared node replaced by rule \eqref{eq:sharedtie} are leaf nodes.
There exists also inner shared nodes, for the representation of tuplets, 
possibly with ratio notations, 
like in Figure~\ref{fig:ratios}. % and Example~\ref{ex:ratiounshare}.
We can treat these nodes with the following rule. % for all $n > 1$:
\begin{equation}
\Tuplet_n^{\< u_1,\ldots, u_n>}(x_1, \ldots, x_n) \to x_1^{\< u_1>}, \ldots, x_n^{\< u_n>}
\label{eq:unshare}
\end{equation}
where $n > 1$, the node $v$ labelled with $\Tuplet_n$ has $n$ incoming nodes $u_1,\ldots, u_n$
and the time intervals of the edges $\<u_1, v>,\ldots, \<u_n, v>$ all have the same length.

\begin{figure}
\begin{center}
\begin{tikzpicture}
\matrix[column sep=0mm, row sep=3mm]
{
\node(la){$u_1$}; & \node{\ldots};  & \node(lb){$u_n$}; & & \node(ra){$u_1$}; & \node{\ldots};  & \node(rb){$u_n$}; \\
                  & \node(div){$\Tuplet_n$}; & & \node{$\longrightarrow$}; \\
\node(lc){$x_1$}; & \node{\ldots};  & \node(ld){$x_n$}; & & \node(rc){$x_1$}; & \node{\ldots};  & \node(rd){$x_n$}; \\
};
\draw [-,thick] (la) -- (div);
\draw [-,thick] (lb) -- (div);
\draw [-,thick] (div) -- (lc);
\draw [-,thick] (div) -- (ld);
\draw [-,thick] (ra) -- (rc);
\draw [-,thick] (rb) -- (rd);
\end{tikzpicture}
\end{center}
\caption{Graph presentation of rule~\eqref{eq:unshare}.}
\label{fig:unshare}
\end{figure}
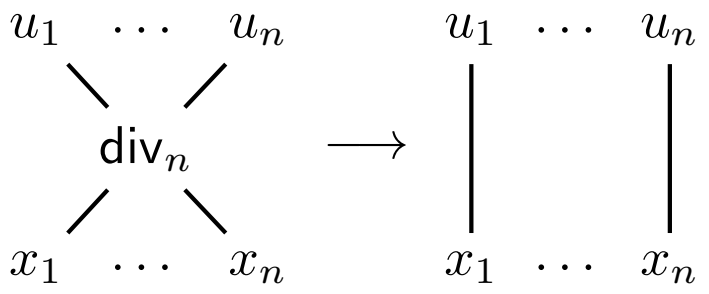

The rule \eqref{eq:unshare} deletes the node $v$ (labelled with $\Tuplet_n$), 
and all the edges  $\<u_1, v>,\ldots, \<u_n, v>$,
as well as the edges $\<v, v_1>,\ldots, \<v, v_n>$,
where $v_1, \ldots v_n$ are the outgoing nodes of $v$, labelled respectively with $x_1, \ldots x_n$, 
and it creates new edges $\<u_1, v_1>,\ldots, \<u_n, v_n>$, 
see Figure~\ref{fig:unshare}.

The above rules can be used to completely suppress the node sharings, 
\ie transform a TSM dag into a tree, as illustrated in the following example.

\begin{example}\label{ex:ratiounshare}
Let us consider a TSM dag (left column below) containing
a triplet node $\Div_3$ with two incoming edges.
It therefore represents a ratio~$3:2$.
Below we use the symbol $\tie$ instead of $\Tie$ to lighten presentation.

\begin{center}
\begin{tabular}{ccc}
\includegraphics[height=8mm]{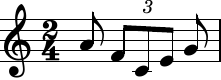}\\
\begin{tikzpicture} [baseline,-,thick]
\tikzstyle{level 1}=[level distance=9mm, sibling distance=12mm]
\tikzstyle{level 2}=[level distance=9mm, sibling distance=9mm]
\tikzstyle{level 3}=[level distance=9mm, sibling distance=6mm]
\node {$\Div_2$}
	child { node {$\Div_2$} 
		child { node {$\LA_4$} }
		child[sibling distance=12mm] { node(share1) {$\Tuplet_3$} 
			child { node {$\FA_4$} }
			child { node {$\DO_4$} }
			child { node {$\MI_4$} } } }
	child { node(share0) {$\Div_2$} 
		child { node {$\ $} edge from parent [draw=none] }
		child { node {$\SOL_4$} } };
\draw (share0) to (share1);
\end{tikzpicture}
&
\begin{tikzpicture} [baseline,-,thick]
\tikzstyle{level 1}=[level distance=9mm, sibling distance=12mm]
\tikzstyle{level 2}=[level distance=9mm, sibling distance=9mm]
\tikzstyle{level 3}=[level distance=9mm, sibling distance=10mm]
\tikzstyle{level 4}=[level distance=8mm, sibling distance=5mm]
\node {$\Div_2$}
	child { node {$\Div_2$} 
		child { node {$\LA_4$} }
		child[sibling distance=12mm] { node(share1) {$\Div_3$} 
			child { node {$\Div_2$} 
				child { node {$\FA_4$} }
				child { node {$\tie$} } }
			child { node {$\Div_2$} 
				child { node {$\DO_4$} }
				child { node {$\tie$} } }
			child { node {$\Div_2$} 
				child { node {$\MI_4$} }
				child { node {$\tie$} } } } }
	child { node(share0) {$\Div_2$} 
		child { node {$\ $} edge from parent [draw=none] }
		child { node {$\SOL_4$} } };
\draw (share0) to (share1);
\end{tikzpicture}
&
\begin{tikzpicture} [baseline,-,thick]
\tikzstyle{level 1}=[level distance=9mm, sibling distance=12mm]
\tikzstyle{level 2}=[level distance=9mm, sibling distance=9mm]
\tikzstyle{level 3}=[level distance=9mm, sibling distance=16mm]
\tikzstyle{level 4}=[level distance=8mm, sibling distance=5mm]
\node {$\Div_2$}
	child { node {$\Div_2$} 
		child { node {$\LA_4$} }
		child[sibling distance=12mm] { node(share1) {$\Div_2$} 
			child { node {$\Div_3$} 
				child { node {$\FA_4$} }
				child { node {$\tie$} } 
				child { node {$\DO_4$} } }
			child { node {$\Div_3$} 
				child { node {$\tie$} }
				child { node {$\MI_4$} }
				child { node {$\tie$} } } } }
	child { node(share0) {$\Div_2$} 
		child { node {$\ $} edge from parent [draw=none] }
		child { node {$\SOL_4$} } };
\draw (share0) to (share1);
\end{tikzpicture}
\end{tabular}
\end{center}
The second and third above TSM dags
are obtained from the first one by application of the procedure
described at the end of Section~\ref{sec:trs-permutation}, 
in order the replace the subdag at $\Div_3$ by an equivalent subdag with a top $\Div_2$.
This done, we can apply \eqref{eq:unshare} to the last above dag, 
because the two edges incoming into the innermost node $\Div_2$ have the same duration.	
It results in the following TSM tree (without shared node):
\begin{center}
\begin{tabular}{ccc}
\begin{tikzpicture} [baseline,-,thick]
\tikzstyle{level 1}=[level distance=9mm, sibling distance=24mm]
\tikzstyle{level 2}=[level distance=9mm, sibling distance=9mm]
\tikzstyle{level 3}=[level distance=9mm, sibling distance=5mm]
\tikzstyle{level 4}=[level distance=8mm, sibling distance=5mm]
\node {$\Div_2$}
	child { node {$\Div_2$} 
		child { node {$\LA_4$} }
		child { node {$\Div_3$} 
			child { node {$\FA_4$} }
			child { node {$\tie$} } 
			child { node {$\DO_4$} } } }
	child { node(share0) {$\Div_2$} 
		child { node {$\Div_3$} 
			child { node {$\tie$} }
			child { node {$\MI_4$} }
			child { node {$\tie$} } }
		child { node {$\SOL_4$} } };
\end{tikzpicture}
&
\raisebox{-28pt}{\includegraphics[height=9mm]{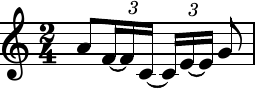}}
\end{tabular}
\end{center}
\endex
\end{example}

The following rule deletes a division which is made unnecessary
by an immediate reconciliation of all its outgoing edges.
\begin{equation}
\Tuplet_n^{\ell}(x^{\< \overbrace{v, \ldots, v}^{n}>} \to x^{\ell}
\label{eq:unsharediv}
\end{equation}
where $n > 1$, $v$ is the node labelled with $\Tuplet_n$.

The rule \eqref{eq:unsharediv}) deletes the node $v$ (labelled with $\Tuplet_n$), 
the $m$ edges $\< u_1, v>, \ldots, \< u_m, v>$ incoming into $v$,
where $\< u_1, \ldots, u_m> = \ell = \incoming(v)$, 
and the $n$ duplicated edges $\< v, v_1>$ outgoing from $v$, 
where $v_1$ is the node labelled with $x$, 
and it creates $m$ new edges $\< u_1, v_1>, \ldots, \< u_n, v_1>$.

\subsection{Rewriting and Polyphony}\label{sec:chordification}\label{sec:polyphony}
In order to illustrate the application of the above rewrite rules, 
we present in this section an example 
of reduction of a polyphonic extract into a sequence of chords. %monophony with chords.
More generally, such process, sometimes called 
%is to implement by rewriting %some polyphony content with 
\emph{chordification}~\cite{Cuthbert10music21},
consolidates several voices into 
a single %homophonic 
voice with the same piano-roll equivalent, 
using chords and ties for simulating polyphony
while preserving the rhythms in the original voices,
even when they are not %necessarily 
synchronized.
%By homophonic, we mean a voice containing notes, rests and chords.
%Intuitively, the consolidated voice can be seen as a sequence of chords, 
%with one chord for each of onset in the initial voices. 
%...similar to the notion of \emph{contig} found in literature \cite{contig}.

Starting with a TSM representation of the voices, rooted with a $\Fork$, 
we propagate $\Fork$ symbols downwards, as far as possible, 
by recursive application of the permutation rule \eqref{eq:forkdiv}
presented in Section~\ref{sec:trs-swap}.
Like rule \eqref{eq:forkdiv}, this procedure is actually restricted to TSM trees.
A representation of voices as TSM dags, with node sharing, 
shall first be converted into trees, 
with the techniques of introduction of ties 
and reduction of ratios presented in Section~\ref{sec:rew-tieshare}.

%The rule \eqref{eq:forkdiv} for swapping $\Fork$ and $\Tuplet$ symbols require that all 
%children of $\Fork$ have the same outgoing arity.
%To ensure this property, ***

%let us consider a tree of the form 
%$\Fork\bigl(\Tuplet_m(s_1, \ldots, s_m), \Tuplet_n(t_1, \ldots, t_n)\bigr)$, with $n < m$. 
%In order to perform a swap of $\Fork$ and $\Tuplet$,
%we shall transform $\Tuplet_m(s_1, \ldots, s_m)$ 
%into an equivalent $\Tuplet_n(s'_1, \ldots, s'_n)$. 

%\begin{figure}
%\begin{tabular}{ccc}
%\includegraphics[scale=0.5]{score/Fantaisiestucke73/Fantaisiestucke73_1.pdf} & & \includegraphics[scale=0.5]{score/Fantaisiestucke73/Fantaisiestucke73_2.pdf}\\
%... & & ...
%\end{tabular}
%\end{figure}

% complete exemple with polyrhythm
\input{ex-fantaisiestucke}

The pseudo-chords in the result of the processus described in Example~\ref{ex:chordification}
are actually built with the symbol $\Fork$ instead of $\Chord$ but the semantics of these two symbols is the same.
They describe slices of score elements, %transcribing the MIDI input
sometimes called \emph{contigs} in the literature~\cite{Chew04voicesep,Guiomard16contigs},
ordered by onset time (every slice contains at least one starting note).
In general, contigs, build with a $\Fork$ at top, may contain notes or chords.
% a sequence of pseudo-chords with inner $\Fork$
%
We just presented the process of chordification %described above 
on an example but it can be ran generally to every TSM tree, without failing.
\florent{Example Music21?}
Combined with a linearization of the resulting TSM tree,
it provides a \emph{tokenization} procedure that preserves the chronological order 
of the events in the score~\cite{Fradet21miditok,Amagasu24tokenization}.

The transformation in the other direction, 
from a sequence of contigs into voices,
can be performed similarly,
%Somehow an inverse chordification, 
with an upward propagation of $\Fork$ symbols,  
by applying the rules in the opposite direction, 
and with intermediate steps of simplification with rules 
like \eqref{eq:norm-tie} and \eqref{eq:norm-chordcont}.
%Note that, if we reason only with note symbols (\emph{note values}), 
%this inverse-chordification process is more difficult to implement 
%than chordification like in Example~\ref{ex:chordification}.
In Section~\ref{sec:transcription}, 
we present an application of such a procedure to MIDI-to-score transcription,
more precisely to the sub-problem of voice separation. 

\subsection{Tree vs String Rewriting}\label{sec:srs}
Rewriting can also be performed on sequences of symbols (strings),
with rules defining the replacement of a subsequence (lhs of the rule)
by another subsequence (rhs of the rule)~\cite{Book93SRS}.
One might wonder why using rewrite rules for TSM dags or trees, 
instead of their simpler string rewriting counterparts.
The answer lies in \emph{context}:
the rewrite rules for TSM trees and dags, 
by matching a lhs pattern with some dag or tree structure,
implicitly take into account the structural context of a node that is to be rewritten.
In other terms, the application of TSM dag rewriting is constrained by contextual information about structure, 
that can be related \eg to the metre.
String rewriting is not capable of taking into account such information, at least not in its simple form.
The following example shows a concrete illustration of this difference.

\begin{example}\label{ex:srs}\label{ex:staccato}
Assume that we want to transform, in a score, a pattern made of 
an eighth note followed by an eighth rest into a quarter note with a staccato mark.
That can be done in TSM settings with a rule of the form:
\begin{equation}
\Div_2^\ell(\Note, \Rest) \to \dot{\Note}^\ell\
\label{trs:staccato}
\end{equation}
where the $\dot{\Note}$ represents a leaf label note with a staccato attribute.

Figure~\ref{fig:exrewriteseq} (first and last column) 
shows two bars with respective time signatures 3/4 and 6/8
and the corresponding TSM tree representations.
The sequence of notes and rests, along with their durations, is actually the same for both bars:
3 eighth notes, one eighth rest, then 2 more eighth notes.
The lhs of rule \eqref{trs:staccato}
occurs in the TSM tree representing the 3/4 bar (left column) 
and therefore rewriting can be performed as expected, 
resulting into the TSM tree in the middle column, 
which corresponds to the bar displayed above it, 
with appropriate notation for a 3/4 bar.

A similar string rewriting rule that would replace a rest followed by a note of the same duration
with a staccato note, would also apply to the sequence of notes and rests,
as depicted in the second raw of Figure~\ref{fig:exrewriteseq}.
This rule would of course also apply to the (same) sequence of notes and rests
corresponding to the 6/8 bar (right column), with the same effect.
%since we have the same sequences of symbols for the 6/8 and the 3/4 bar.  %because it is the same sequence 
However, the result of this rewriting gives the notation of middle column, 
which is not in phase with a 6/8 meter.
The  situation is not the same with the TSM tree representing the 6/8 bar.
Indeed, the lhs of rule \eqref{trs:staccato} is not matched, 
and therefore rewriting cannot be performed.
The reason is that the structure of the TSM tree representation reflects the~6/8 time signature of the bar, 
and the lhs does not fit into that metre.
\endex
\end{example}

\input{fig-exrewriteseq}

\subsection{Properties and Rewriting Strategies} \label{sec:trs-th}
%\subsection{Theoretical Properties}
Two important theoretical properties in the theory of tree reductions~\cite{DershowitzJouannaud90}
are the \emph{confluence}: whether every two diverging rewriting of one dag will eventually converge, 
and the \emph{termination}: every rewrite sequence eventually terminates with a non-rewritable dag 
(\emph{normal form}).
Obviously, the union of all rules in Sections~\ref{sec:trs-simplification}, \ref{sec:trs-swap} and \ref{sec:rew-tie}
is not terminating since it contains some rules and their symmetric, like
\eqref{eq:norm-rest} and \eqref{eq:split-rest}.
But in practice, one shall consider subsets of this set of rules, 
like in Example~\ref{ex:chordification} for chordification, 
or with the complementary subset (of symmetric rules) for inverse-chordification
(transformation of a contig sequence into voices).

Termination, and more efficient normalization
can be achieved by application of strategies~\cite{Kirchner15strategies}.
In TSM, we propose the following strategies:
\begin{itemize}
\item \emph{innermost} strategy (bottom-up, eager evaluation): inner sub-dags are rewritten before outer dags,
\ie a dag can rewritten at its root node only when all its strict sub-dags cannot be rewritten anymore.
\item \emph{outermost} strategy (top-down, lazy evaluation): outer dags are rewritten before inner (strict) sub-dags,
\ie always rewrite at root when possible.
\item \emph{iteration}: we perform rewrite passes with innermost or outmost strategies 
until no rewriting is possible anymore.
\end{itemize}
%construction to combine such Strategies
The above strategies have been sufficient so far for our purposes;
Some more general control combinators could be added if needed~\cite{Qin24shoggoth}.

%\florent{$\to$ conclusion?}
%use of formal language formalism to represent set of descendants in this context
%
% in related to language...
% prove, statically
% that a subset of the above rules,
% with appropriate strategies, 
% will automatically transform one notation into a preferable one.

%%%%%%%%%%%%%%%%%%%%%%%%%%%%%%%%%%%%%%%%%%%%%%%%%%
%% Languages
%%%%%%%%%%%%%%%%%%%%%%%%%%%%%%%%%%%%%%%%%%%%%%%%%%
\section{Tree Score Languages}
\label{sec:language}\label{sec:languages}%\label{sec:TA}
In this section, we present formalisms that allow for 
finite representations of infinite sets of TSM dags (called languages).
This can be useful, for instance, in order to ensure that a TSM dag conforms to a given schema,
to model user preferences in terms of music notation, 
or to control the application of the rewriting rules described 
in Section~\ref{sec:rewriting}, 
\eg to apply a certain rule only to a given type of dag.

In these settings, 
one important assumption is the finiteness of 
the alphabet~$\Alphabet$ of node labels. 
Section~\ref{sec:alphabet} is not very precise 
regarding the incoming and outgoing arities of the symbols presented
(with the exception of $\Bar$). %, which has an incoming bound of at most one.
With some reasonable assumptions, we can set bounds on these values, 
based on considerations regarding the desired notation. 
For instance, such as the assumed shortest notes values
(maximal number of flags) will determine the maximal outgoing arity for $\Div$.
The maximal number of voices is the maximal outgoing arity for $\Fork$, and so on.

\subsection{Unweighted Languages} \label{sec:ta}
There are grammar models generating words, 
as well as labeled trees or graphs.
Here we consider a simple model for the generation of TSM dags, 
similar to \emph{dag automata} of~\cite{KamimuraSlutzki81,QuernheimKnight12daga,BlumDrewes19DAG}.
\florent{= \cite{QuernheimKnight12daga}? TBC}
\florent{$\neq$ \cite{KamimuraSlutzki81}; $\emptyset$ undec. pour \cite{KamimuraSlutzki81} cf. \cite{Chiang18weighteddagautomata}}
\florent{\cite{KamimuraSlutzki81} $<$ \cite{QuernheimKnight12daga} $\neq$ \cite{Chiang18weighteddagautomata}}

\paragraph{Definition.}
A \emph{dag grammar}~\cite{BlumDrewes19DAG} $\G$ over $\Alphabet$ is made of %a tuplet $(\NT, \qinit, \Prod)$
a finite set $\NT$ non-terminal symbols,
denoted by letters $p$ or $q$,
%$\qinit \in Q$ is the initial non-terminal, 
and a finite set $\Prod$ of production rules of the form:
\[ p_1,..., p_n \to a(q_1,...,q_m) \]
where 
%\begin{itemize}
$p_1,..., p_n$ and $q_1,...,q_m$ are non terminals, 
$n \geq 0$, $m \geq 0$
(when $m=0$ the parentheses may be omitted),
and $a \in \Sigma_{n, m}$. % is a symbol with in-arity $n$ and out-arity $m$.
%\end{itemize}

In order to define the generation of dags with such a grammar, % (application of production rules):
%configuration 
we consider \emph{partial dags} with some \emph{pending edges}, 
with a source but no target, labeled by non-terminals of $\NT$.
Such an edge is denoted $(v, p)$, where $v$ is the source and $p \in \NT$ is its label.
A partial dag can contain also 
other (complete) edges that are unlabeled,
and nodes labeled by symbols in $\Alphabet$ (whose arities correspond to in- and out-degrees).

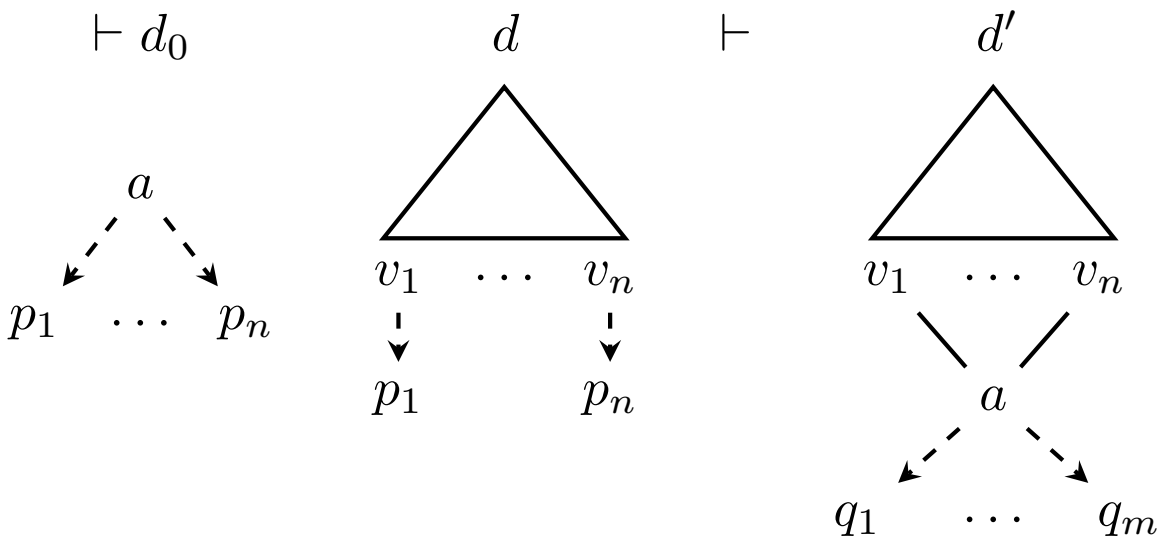
\begin{figure}
\begin{center}
\begin{tabular}{cccc}
$\vdash d_0$ & $d$ & $\vdash$ & $d'$\\[1mm]	
\begin{tikzpicture} [baseline,-,thick,>=stealth]
\tikzstyle{level 1}=[level distance=9mm,sibling distance=7mm]
\tikzstyle{level 2}=[level distance=9mm,sibling distance=9mm]
\tikzstyle{level 3}=[level distance=9mm,sibling distance=9mm]
\node {$a$} 
	child { node {$p_1$} edge from parent [->,dashed] }
	child { node {$\ldots$} edge from parent [draw=none] }
	child { node {$p_n$} edge from parent [->,dashed] };
\end{tikzpicture}
& 
\begin{tikzpicture}[baseline,-,thick,>=stealth,
	                triangle/.style={isosceles triangle,draw,shape border rotate=90,isosceles triangle stretches,minimum width=16mm,minimum height=10mm}]
\tikzstyle{level 1}=[level distance=6mm,sibling distance=7mm]
\tikzstyle{level 2}=[level distance=8mm,sibling distance=9mm]
\tikzstyle{level 3}=[level distance=9mm,sibling distance=9mm]
\node[triangle] {$\,$} 
	child { node {$v_1$} edge from parent [draw=none] 
		child { node {$p_1$} edge from parent [->,dashed] } }
	child { node {$\ldots$} edge from parent [draw=none] }
	child { node {$v_n$} edge from parent [draw=none]
		child { node {$p_n$} edge from parent [->,dashed] } }; 
\end{tikzpicture}
& &
\begin{tikzpicture}[baseline,-,thick,>=stealth,
	                triangle/.style={isosceles triangle,draw,shape border rotate=90,isosceles triangle stretches,minimum width=16mm,minimum height=10mm}]
\tikzstyle{level 1}=[level distance=6mm,sibling distance=7mm]
\tikzstyle{level 2}=[level distance=8mm,sibling distance=9mm]
\tikzstyle{level 3}=[level distance=8mm,sibling distance=9mm]
\node[triangle] {$\,$} 
	child { node(v1) {$v_1$} edge from parent [draw=none] }
	child { node {$\ldots$} edge from parent [draw=none] 
		child { node(a) {$a$} edge from parent [draw=none]  
			child { node {$q_1$} edge from parent [->,dashed] }
			child { node {$\ldots$} edge from parent [draw=none] }
			child { node {$q_m$} edge from parent [->,dashed] } } }
	child { node(vn) {$v_n$} edge from parent [draw=none] };
\draw (v1) to (a);	
\draw (vn) to (a);	
\end{tikzpicture}
\end{tabular}
\end{center}
\caption{TSM dag generation with a grammar.} 
\label{fig:runs}
\end{figure}

The set of partial dags generated by a dag grammar $\G$ as above is defined recursively as follows
(see also Figure~\ref{fig:runs}).
We define in parallel an ordered sequence of pending edges, 
called $\pending(\tsmdag)$, in every such partial dag $\tsmdag$.
\begin{itemize}
\item For all production rule $\to a(q_1, ..., q_m)$, in $\Prod$, 
with $a\in \Sigma_{0, m}$, 
there is a partial dag $\tsmdag_0$ generated by $\G$, with:
%\begin{itemize}
a single node $v_0$ labeled with $a$, 
$m$ pending outgoing edges $(v_0, q_1), \ldots, (v_0, q_m)$, 
and no other edges.
We let $\pending(d_0)$ be the above sequence of pending edges. % (in this order)
%\end{itemize}
%
\item For all a partial dag $\tsmdag$ generated by $\G$,
all subsequence $(v_1, p_1), \ldots, (v_n, p_n)$ of $pending(\tsmdag)$
(say $pending(\tsmdag) = \ell, (v_1, p_1), \ldots, (v_n, p_n), \ell'$ where $\ell$ and $\ell'$ are subsequences),
and all production rule $p_1, \ldots, p_n \to a(q_1, \ldots, q_m)$ of~$\Prod$, with $a\in \Sigma_{n, m}$, 
there is a partial dag $\tsmdag'$ obtained from $\tsmdag$ as follows:
\begin{itemize}
\item add a node $v$ labeled with $a$,
\item add this node $v$ as the target of the $n$ pending edges
      i.e.,  for all $1 \leq i \leq n$, replace $(v_i, p_i)$ with $(v_i, v)$ 
     (these edges are no longer pending, hence no longer labeled),
\item add $m$ pending edges outgoing from $v$: $(v, q_1), \ldots, (v, q_m)$.
\item Let $pending(\tsmdag') = \ell, (v, q_1), \ldots, (v, q_m), \ell'$  ($m$ may be 0).
\end{itemize}
\end{itemize}

% !TEX root = TSM.tex

The first point above  
defines the generation of a root node
labelled with with $a\in \Sigma_{0, m}$.
Note that production rules of the form 
$\to a(q_1, ..., q_m)$, without incoming edges, 
serve as initializers for the generation of dags.
Therefore, dag grammars as above do not need 
distinguishing an initial non-terminal in $\NT$.
The case $m=0$ in the second point above
generates a leaf node and removes pending edge 
whereas no new one is added.
The generation will be able to terminate thanks to such cases.
%
%We denote by $\vdash \tsmdag_0$ and $\tsmdag\vdash \tsmdag'$, 
%and write~$\vdash^*$ for the reflexive and transitive closure of $\vdash$.

The language of the dag grammar $\G$, 
denoted by $L(\G)$,  is the set of 
dags without pending edges generated by $\G$.
A simpler equivalent definition~\cite{BlumDrewes19DAG}
(from an automata theoretic non-generative point of view)
is that $L(\G)$ is the set of dags $\tsmdag$ labelled with $\Alphabet$
such that there is a mapping $\rho$ (called a \emph{run}) 
from edges of~$\tsmdag$ into $\NT$ 
that is conform to the production rules of $\Prod$, 
\ie such that 
for every node~$v$ of~$\tsmdag$ labelled with~$a \in \Alphabet$,
it holds that $\rho(\incoming(v)) \to a\bigl(\rho(\outgoing(v))\bigr)$ 
belongs to $\Prod$.

The standard grammars and automata for words and trees,
and associated families of \emph{regular languages},
are particular cases of the above dag grammars:
$n \leq 1$ in all rules for tree automata~\cite{tata}
and $n \leq 1$ and $m \leq 1$ in all rules for word automata.

\begin{example} \label{ex-schema0}
The dag grammar with the following production rules
generates TSM dags with a form that is common for parts
in MusicXML and MEI documents
(see the so called \emph{timewise} representation 
 in the right column of Figure~\ref{fig:timewise}):
 a sequence of bars, ended with $\dBar$, 
 each bar containing two voices.
%$\Bar$/$\Fork$
\[
\begin{array}{rclcrclcrcl}
   & \to & \Bar(q, q')       & & q'  & \to & \Bar(q, q') & & q' & \to & \dBar\\
 q & \to & \Fork_2(q_0, q_0) & & q_0 & \to & \Rest\\
\end{array}
\]
In these rules, there are two $\Bar$ symbols, 
with incoming arities 0 and 1, both denoted by $\Bar$ by abuse.

The voices in these dags will always be empty (filled with a single rest).
In order to add a bit of variety, we can complete the production rules with:
\[
\begin{array}{rclcrclcrcl}
q_0 & \to & \Note & & q_0 & \to & \Div_2(q_1, q_1) & & q_0 & \to & \Div_3(q_1, q_1, q_1)\\
q_1 & \to & \Note & & q_1 & \to & \Rest 
\end{array}
\]
Assuming a 2/4 time signature, 
we can now have voices containing one half note, 
two quarter notes or rests, 
or a triplet of quarter notes or rests.
\endex
\end{example}

The dag grammar of Example~\ref{ex-schema0}
defines a (very simple) schema of scores, 
and we can be interested in checking whether a given TSM dag conforms to this schema
before starting some processing on it.
For instance, it may be important for the processing to ensure that bars contain voices
and not the opposite.

Note in particular the use of an auxiliary non-terminal $q'$
in this grammar. 
It represents the type of TSM dags, 
rooted with $\Bar$ or $\dBar$, that are allowed to be present as the 
second child of a $\Bar$ node.
This feature is used to ensure typing constraints in TSM dags, 
such as, for instance, those expressed for the symbols 
$\Deco$ and $\Chord$ in Section~\ref{sec:inner}.

\begin{figure}
\begin{center}
\begin{tabular}{ccccc}
$\bullet$ 
&
\begin{tikzpicture} [baseline,-,thick,>=stealth]
\tikzstyle{level 1}=[level distance=8mm,sibling distance=6mm]
\node {$\div_2$} 
	child { node {$\bullet$} }
	child { node {$\bullet$} };
\end{tikzpicture}
&
\begin{tikzpicture} [baseline,-,thick,>=stealth]
\tikzstyle{level 1}=[level distance=8mm,sibling distance=9mm]
\tikzstyle{level 2}=[level distance=8mm,sibling distance=6mm]
\node {$\div_2$} 
	child { node {$\bullet$} }
	child { node {$\div_2$}
		child { node {$\bullet$} }
		child { node {$\bullet$} } };
\end{tikzpicture}
&
\begin{tikzpicture} [baseline,-,thick,>=stealth]
\tikzstyle{level 1}=[level distance=9mm,sibling distance=9mm]
\tikzstyle{level 2}=[level distance=8mm,sibling distance=6mm]
\node {$\div_2$} 
	child { node {$\div_2$}
		child { node {$\bullet$} }
		child { node {$\bullet$} } }
	child { node {$\bullet$} };
\end{tikzpicture}
&
\begin{tikzpicture} [baseline,-,thick,>=stealth]
\tikzstyle{level 1}=[level distance=9mm,sibling distance=10mm]
\tikzstyle{level 2}=[level distance=8mm,sibling distance=6mm]
\node {$\div_2$} 
	child { node {$\div_2$}
		child { node {$\bullet$} }
		child { node {$\bullet$} } }
	child { node {$\div_2$}
		child { node {$\bullet$} }
		child { node {$\bullet$} } };
\end{tikzpicture}
\end{tabular}

\begin{tabular}{cccccc}
\begin{tikzpicture} [baseline,-,thick,>=stealth]
\tikzstyle{level 1}=[level distance=8mm,sibling distance=9mm]
\tikzstyle{level 2}=[level distance=8mm,sibling distance=6mm]
\node(share0) {$\div_2$} 
	child { node {$\ $} edge from parent [draw=none] }
	child { node {$\div_2$}
		child { node(share1) {$\bullet$} }
		child { node {$\bullet$} } };
\draw (share0) to[bend right=45] (share1);
\end{tikzpicture}
&
\begin{tikzpicture} [baseline,-,thick,>=stealth]
\tikzstyle{level 1}=[level distance=8mm,sibling distance=9mm]
\tikzstyle{level 2}=[level distance=8mm,sibling distance=6mm]
\node(share0) {$\div_2$} 
	child { node {$\div_2$}
		child { node {$\bullet$} }
		child { node(share1) {$\bullet$} } }
	child { node {$\ $} edge from parent [draw=none] };
\draw (share0) to[bend left=45] (share1);
\end{tikzpicture}
&
\begin{tikzpicture} [baseline,-,thick,>=stealth]
\tikzstyle{level 1}=[level distance=8mm,sibling distance=10mm]
\tikzstyle{level 2}=[level distance=8mm,sibling distance=6mm]
\node {$\div_2$} 
	child { node {$\div_2$}
		child { node {$\bullet$} }
		child[sibling distance=10mm] { node(share1) {$\bullet$} } }
	child { node(share0) {$\div_2$}
		child { node {$\ $} edge from parent [draw=none] }
		child { node {$\bullet$} } };
\draw (share0) to (share1);
\end{tikzpicture}
&
\begin{tikzpicture} [baseline,-,thick,>=stealth]
\tikzstyle{level 1}=[level distance=8mm,sibling distance=6mm]
\tikzstyle{level 2}=[level distance=8mm,sibling distance=6mm]
\node {$\div_2$} 
	child { node {$\bullet$} }
	child { node {$\div_2$}
		child { node {$\bullet$} edge from parent [double] } };
\end{tikzpicture}
&
\begin{tikzpicture} [baseline,-,thick,>=stealth]
\tikzstyle{level 1}=[level distance=8mm,sibling distance=6mm]
\tikzstyle{level 2}=[level distance=8mm,sibling distance=6mm]
\node {$\div_2$} 
	child { node {$\div_2$}
		child { node {$\bullet$} edge from parent [double] } }
	child { node {$\bullet$} };
\end{tikzpicture}
&
\begin{tikzpicture} [baseline,-,thick,>=stealth]
\tikzstyle{level 1}=[level distance=8mm,sibling distance=6mm]
\tikzstyle{level 2}=[level distance=8mm,sibling distance=6mm]
\node {$\div_2$} 
	child { node {$\div_2$}
		child { node {$\bullet$} edge from parent [double] } }
	child { node {$\div_2$}
		child { node {$\bullet$} edge from parent [double] } };
\end{tikzpicture}
% \begin{tikzpicture} [baseline,-,thick,>=stealth]
% \tikzstyle{level 1}=[level distance=8mm,sibling distance=9mm]
% \tikzstyle{level 2}=[level distance=8mm,sibling distance=6mm]
% \node(share0) {$\div_2$} 
% 	child { node {$\ $} edge from parent [draw=none] }
% 	child { node {$\div_2$}
% 		child { node(share1) {$\bullet$} edge from parent [double] } } ;
% \draw (share0) to[bend right=45] (share1);
% \end{tikzpicture}
\end{tabular}
\end{center}
\caption{Some TSM dags generated by the dag grammars of Example~\ref{ex-schema1}
\quad 
($\div_2$ stands for $\Div_2$ and $\bullet$ for $\Note$ or $\Rest$).}
\label{fig:schema1}
\end{figure}
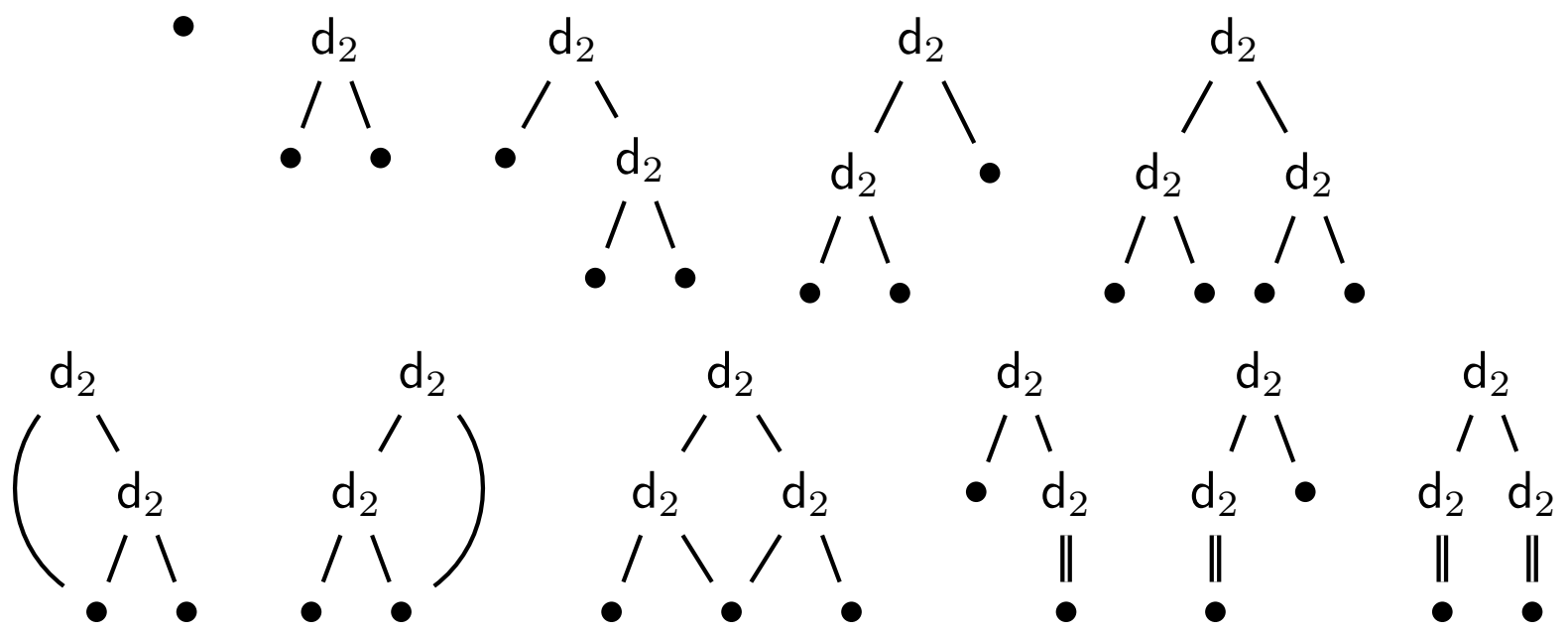

\begin{example} \label{ex-schema1}
Let us come back to the dag grammar of Example~\ref{ex-schema0}, 
suppress the rule 
$q_0 \to \Div_3(q_1, q_1, q_1)$
and add a new non-terminal $q_2$ and
the three following production rules for generating eight notes.
\[
\begin{array}{rclcrclcrcl}
q_1 & \to & \Div_2(q_2, q_2) & & q_2 & \to & \Note & & q_2 & \to & \Rest 
\end{array}
\]
The TSM dags generated by this grammar
are depicted in the first row of Figure~\ref{fig:schema1}.
This grammar actually generates only trees 
since all lhs of its production rules have length at most 1.
Let us add the following production rules for sharing some leaf nodes.
\[
\begin{array}{rclcrclcrcl}
q_1, q_2 & \to & \Note \mid \Rest & & 
q_2, q_1 & \to & \Note \mid \Rest & & 
q_2, q_2 & \to & \Note \mid \Rest 
\end{array}
\]
The grammar obtained generates all the dags of Figure~\ref{fig:schema1}
(for simplicity we display only the subdags $d$ embedded in a dag of the form $\Bar(d, \dBar)$).
The dags in the first row % like before, 
are generated using the production rules whose lhs has a length at most 1.
The generation of the dags in the second row involves production rules with lhs of length 2:
For first dag and second dag (in the second row), 
embedding representations of dotted quarter notes, 
we need production rules with lhs respectively $q_1, q_2$ and $q_2, q_1$.
For the other dags in the second row, 
%third dag, representing a syncope pattern, 
we need production rules with lhs $q_2, q_2$.
The three last dags in the second row of Figure~\ref{fig:schema1},
contain an unnecessarily complex representation of a simple note figure of a quarter note, 
with a division by 2 immediately shared.
Such undesirable pattern can be simplified with the rewrite rule \eqref{eq:unsharediv}.
%which are complex representation of simple note figure: 
%two quarter notes for the fourth and one half note for the fifth.
%one can fix such absurd cases by application of the rule~\ref{trs}
\endex
\end{example}

\begin{example} \label{ex-schema2}
In order to prevent the generation of ill-formed dags like 
the three last ones in the second row of Figure~\ref{fig:schema1}
with the last grammar in Example~\ref{ex-schema1},  %the two latter, 
we add non-terminals $q_2^\ell$ and $q_2^r$
for a finer control of node sharing
in production rules.
Let us delete, in the grammar of Example~\ref{ex-schema1},
the three production rules 
with two non-terminals in lhs, 
and add the following production rules instead:
\[
\begin{array}{rclcrclcrcl}
q_1 & \to & \Div_2(q_2, q_2^r) & & q_1 & \to & \Div_2(q_2^\ell, q_2) \\
q_1, q_2^\ell & \to & \Note \mid \Rest & & 
q_2^r, q_1 & \to & \Note \mid \Rest & & 
q_2^r, q_2^\ell & \to & \Note \mid \Rest 
\end{array}
\]
With the two first rule in the above second line,
we can generate the two first dags in the second row of Figure~\ref{fig:schema1}, 
corresponding to dotted quarter notes
and the last rule is involved in the generation of the third dag,
representing a syncope pattern.
However, the other DAGs in the second row can no longer be generated.
\endex
\end{example}

The following example shows how some preferences, in term of notation, 
can be specified formally by the mean of dag grammars.

\begin{example}
Let us come back to the examples %of 4/4 and 9/8 bars
in Example~\ref{ex:meter-trees} and Figures~\ref{fig:meter-Gould} and~\ref{fig:meter-trees}, 
where some notation are preferred to others that hide beat positions that should be highlighted.
We can encode such preferences in dag grammar production rules.

In 4/4 bars, in general, it is recommended to show the position of the third beat
(although there are some exceptions)~\cite{Gould11Notation}.
If the generation %  
of the representation of a 4/4 bar starts
with a production rule of rhs $\Div_4(q_1, q_2, q_3, q_4)$, 
the non-terminal $q_3$ corresponds to the position of the third beat.
In order to enforce the above principle, 
we shall therefore force $q_3$ to occur only at the first position of a lhs of a production rule.
For instance, in order to generate the fourth note in the second dag in the first row
of Figure~\ref{fig:meter-trees}, 
we need a production rule of the form $p_1, q_3, p_3 \to \Note$, 
which is forbidden following the above restriction.
For the first dag of the first row however (preferable notation), 
the $\Tie$ is generated by a production of the form
$q_3, p_2 \to \Tie$, 
which is allowed since $q_3$ in first position of the lhs.

Similarly, it is preferable to 
show at least 2 of the 3 beats of a 9/8 bar~\cite{Gould11Notation}
(see the second row of Figures~\ref{fig:meter-Gould} and~\ref{fig:meter-trees}).
In order to enforce this principle in a dag grammar, 
we consider the non-terminals $q_1, q_2, q_3$ in the rhs 
$\Div_3(q_1, q_2, q_3)$
of a rule starting the generation of the representation of a 9/8 bar.
%$p_1,\ldots, p_n \to \Div_3(q_1, q_2, q_3)$
%that can be applied at the root of the dags in the second row of Figure~\ref{fig:meter-trees}, 
and we forbid that 2 of these non-terminals occur in the same lhs of a production rule. 
Indeed, in order to generate the second dag in the second row of Figure~\ref{fig:meter-trees},
one rule of the form $q_1, q_2, p_3, p_4 \to \Note$ shall be applied, 
for the generation of the first note, which is forbidden because of the occurrences of $q_1$ and $q_2$ in lhs.
It is not the case for the first dag in the second row. % of Figure~\ref{fig:meter-trees}.
%example state "out of meter"
\endex
\end{example}

% notion of normal form = canonical representative...

\paragraph{Properties.}
The class of dag grammar languages is closed 
under union and intersection~\cite{BlumDrewes19DAG}.
Grammars for these set composition operations can classicaly
be computed with a Cartesian product of non-terminal sets.
However, this class is not closed under complementation~\cite{BlumDrewes19DAG}.
This contrasts with the class of tree grammar languages, 
closed under complementation, 
although possibly at the cost of an exponential blowup~\cite{tata}.

%\paragraph{Membership Decision.}
The problem of \emph{membership}, 
whether $\tsmdag \in L(\G)$ 
for a given a dag grammar $\G$ %with $m$ production rules 
and a dag $\tsmdag$ %with $n$ edges, it can be decided in time $O(mn)$ 
is NP complete~\cite{Chiang18weighteddagautomata}.
This holds even when $\G$ is fixed (\emph{non-uniform} case).
A polynomial time dynamic programming algorithm for this problem
is proposed in~\cite{Chiang18weighteddagautomata} 
for the case where $\tsmdag$ has bounded tree-width, which should be sufficient 
for TSM dags corresponding to music scores.

For tree automata, in contrast, the membership problem (uniform case) is decidable in polynomial time~\cite{tata}, 
by labelling each edge $e$ of $\tsmdag$ with the set of non-terminals of $\G$ equal to $\rho(e)$ 
for some run $\rho$ as above in a bottom-up fashion.
This can be done in a bottom-up fashion, starting with the leaf nodes of~$\tsmdag$,
up to the root.
%Once this is done, it just remain to check wether some production rule with empty lhs is applicable to the root node of $\tsmdag$.

The problem of \emph{emptiness}, 
whether $L(\G)$ is empty or not for a given dag grammar $\G$, 
can be decided in polynomial time~\cite{BlumDrewes19DAG}.

The problem of \emph{typechecking}, well studied in the context of XML transformations, 
is to ensure that a given transformation always send trees of a certain type $T_1$
into trees of another safe type $T_2$.
In other terms, that the image,  under the transformation, 
of the set of trees of the expected initial type $T_1$ 
has an empty intersection with a set of trees of an unsafe type $T'_2$.
Under some restrictions, this problem can be reduced to emptiness decision 
for tree automata, using a intersection construction.
It could be possible to apply similar techniques in our context,
using dag grammars in order to guarantee certain safety properties of the score transformation rules,
such as the one presented in section~\ref{sec:rewriting}.
%combined use of rewriting and dag grammars 
%for decision (typechecking) - out of scope

\subsection{Weighted Languages} \label{sec:wta}
The grammars in the previous section are a qualitative model,
in that a TSM dag may or may not belong to the language of a given grammar.
Qualitative extensions to tree and word grammars and automata have been proposed~\cite{Droste09handbook},
which associate a \emph{weight} value with each object (the term of \emph{cost} is also often used).
%quantitative extension of grammars computing a cost for generating an object (word, tree or dag).
%
In the context of generation and processing of TSM dags, 
such formalism can serve the purpose of the evaluation of quality of music notation, 
according to various criteria, 
such as \eg readability of conformity to engraving conventions, % like in Figure~\ref{fig:meter-Gould}, 
or for selecting a preferred notation among several possible ones,
according to user preferences.

In this section, we present a quantitative extension of dag grammars,
which allows us to compute costs of % weights associated with 
TSM dag generations,
as well as some algorithms that may prove useful for solving problems related 
to the processing of musical notation using TSM dags.

%\florent{REF}
% ref \cite{Chiang18weighteddagautomata}

%\paragraph{Weighted dag grammars.}
\paragraph{Definition.}
We shall consider here, as a weight domain, 
the tropical min-plus commutative semiring~\cite{Maclagan15tropical,DrosteKuich09semirings},  
denoted by $\Semiring$ in the following, 
with carrier $\mathbb{Q}^+ \cup \{ +\infty \}$,
equipped with the operators $\mathit{min}$ and $+$ 
of respective neutral elements~$+\infty$ and~$0$.
However, the framework presented works more generally for any weight domain which is a commutative semiring 
with some properties~\cite{Chiang18weighteddagautomata}  
%\cite{Jacquemard22ciaa}.
One other instance is the Viterbi semiring, 
with domain $[0, 1]$ 
and with $\mathit{max}$ instead of $\mathit{min}$, 
$\times$ instead of $+$, 
$0$ instead of $+\infty$ 
and $1$ instead of $0$.

A \emph{weighted dag grammar}~\cite{Chiang18weighteddagautomata} 
is a dag grammar with a weight value in $\Semiring$ for each production rule.
More precisely, assuming that the doubly ranked alphabet~$\Alphabet$ of node labels is finite, 
such a grammar, over $\Alphabet$ and $\Semiring$, 
is made of a finite set $\NT$ non-terminal symbols 
and a mapping $\weight$ 
associating to each $a\in \Alphabet$, 
all $p_1,..., p_{\incoming(a)} \in \NT$, 
and all $q_1,..., q_{\outgoing(a)} \in \NT$, 
a value 
\( \weight(p_1,..., p_{\incoming(a)} \to a(q_1,...,q_{\outgoing(a)})) \in \Semiring\).
We abbreviate this by \( p_1,..., p_{\incoming(a)} \xrightarrow{w} a(q_1,...,q_{\outgoing(a)}) \) 
where $w$ is this weight value.
%is associated with a weight value in $\Semiring$.
In particular, a weight value $+\infty$ means that the production rule won't be applied.

The notion of grammar language is replaced by that of a mapping from TSM dags into $\Semiring$,
where the weight of a dag is the minimum of the weights of all possible generations of this dag with the grammar.
It can be formally defined using the notion of the run of a grammar $\G$ on a dag $\tsmdag$ 
introduced in Section~\ref{sec:ta},
which, as we recall, is a mapping $\rho$ from the edges of $\tsmdag$ to the set~$\NT$ of non-terminals of~$\G$:
\[
\weight(d) = \displaystyle\mathop\mini_{\rho: \mathit{edges}(d) \to \NT} 
\displaystyle\mathop{+}_{v \in \mathit{nodes}(d)}
\weight\bigl(\rho(\incoming(v)) \to \lab(v)(\rho(\outgoing(v)))\bigr)
% \weight(d) = \mini_{\rho \mbox{~run~of~} \G \mbox{~on~} d}
\]
In this definition, the weight of a run $\rho$ (equivalently, a generation of~$\tsmdag$ with~$\G$)
is the sum of the weights of all productions involved in $\rho$, 
and one run of minimal weight is selected 
(by non-determinism reduction with $\min$).

Actually, dag grammars and their language are
particular case of weighted grammars (and associated weight mapping) 
over the boolean semiring, 
with domain $\{ \mathit{true}, \mathit{false}\}$, 
and with $\vee$ instead of $\mathit{min}$, 
$\wedge$ instead of $+$, 
$\mathit{false}$ instead of $+\infty$ 
and $\mathit{true}$ instead of $0$.

\begin{example} \label{ex-weighted0}
Let us extend with weights the simple dag grammar of Example~\ref{ex-schema0}
for a 2/4 time signature.
For the content of bars, we assign the following weight values to productions
(all other productions with $q_0$ or $q_1$ in lhs have weight~$+\infty$):
\[
\begin{array}{rclrclrclrcl}
q_0 & \xrightarrow{1} & \Rest & 
q_0 & \xrightarrow{1} & \Note &
q_0 & \xrightarrow{0} & \Div_2(q_1, q_1) & 
q_0 & \xrightarrow{1} & \Div_3(q_1, q_1, q_1)\\
q_1 & \xrightarrow{1} & \Rest &
q_1 & \xrightarrow{1} & \Note
\end{array}
\]
Intuitively, every symbol of note (half or quarter note) or rest is counted with a weight of 1.
The regular division by 2, following meter, has no weight, 
whereas an irregular divisions by 3 (triplet of quarter notes) has a weight of 1.
%Assuming a 2/4 time signature, 
%we can now have voices containing one half note, 
%two quarter notes or rests, 
%or a triplet of quarter notes or rests.
The generation of the bars and voices
also costs no weight:
\[
\begin{array}{rclcrclcrclcrcl}
   & \xrightarrow{0} & \Bar(q, q')       & & q'  & \xrightarrow{0}  & \Bar(q, q') & & q' & \xrightarrow{0}  & \dBar & & 
 q & \xrightarrow{0}  & \Fork_2(q_0, q_0) \\
\end{array}
\]
We assign a weight of $+\infty$ for every other production with $q$ or $q'$ in lhs.
%In these rules, there are two $\Bar$ symbols, 
%with incoming arities 0 and 1, both denoted by $\Bar$ by abuse.
\endex
\end{example}

\paragraph{Properties.}
The property of closure under union and intersection of dag grammar languages 
(see above Section~\ref{sec:ta})
is generalizable to the closure of weight mappings of weighted dag grammars
under the operators $\mini$ and $+$.
As above, it can be established with a Cartesian product of sets of non-terminals.

The problem of emptiness (existence of a dag of weight strictly smaller than $+\infty$) 
is decidable in polynomial time~\cite{Chiang18weighteddagautomata}. 

\paragraph{$k$-best parsing.}
More interestingly, given a weighted tree grammar $\G$ and an integer $k$,
it is possible to generate the $k$ best weighted trees of $L(\G)$.
This problem, known as \emph{$k$-best parsing},
can be solved in polynomial time\footnote{The worst case time complexity of the algorithm 
%of~\cite{Buchse10nBest} is $O(m + |\mathcal{N}|k \log(m + k))$
of~\cite{Bjorklund22improved-n-best} is $O\bigl(km(\log(m) + \log(k))\bigr)$
where $m$ is the number of production rules with a weight strictly smaller than $+\infty$.}
by a dynamic programming algorithm 
similar to D. Knuth's generalization, 
from graph to hyper-graphs, of Dijkstra’s best path search~\cite{Huang05kbest,Buchse10nBest,Bjorklund22improved-n-best}.
%\cite{Bjorklund19efficient}
%\cite{Bjorklund22improved-n-best}
%
The idea behind such algorithm is that, 
since we consider only non-negative weights in grammars, 
%the application of a production always increases their weight, 
the function associating a weight to a trees is monotonic, 
in the sense that if we replace, in a tree $t$, a subtree by another one of larger weight, 
the weight of $t$ will increase.
Therefore, in order to compute the $k$ trees generated with the smallest weight, 
very roughly, it is sufficient to to store in a table at most $k$ trees for each depth value, 
recursively, by increasing depth, 
starting with depth 0 (trees reduced to a singleton leaf).
%
%We are not aware of known $k$-best parsing algorithm for weighted dag grammars.
A generalization to $k$-best parsing algorithm for weighted dag grammars is proposed in~\cite{QuernheimKnight12dagger}.
% and \cite{QuernheimKnight12daga} ??

\section{Applications}\label{sec:applications}
In this section, we present two applications of TSM
to music processing tasks,
highlighting the usefulness of this representation
as well as the associated theoretical formalisms and algorithms
presented in Sections~\ref{sec:rewriting}, \ref{sec:languages}.

%%%%%%%%%%%%%%%%%%%%%%%%%%%%%%%%%%%%%%%%%%%%%%%%%%
%% diff
%%%%%%%%%%%%%%%%%%%%%%%%%%%%%%%%%%%%%%%%%%%%%%%%%%
\subsection{Score Diffing}\label{sec:diff}
We present a first application of TSM to the comparison
of digital musical score files.
This is a challenging problem, as such content is complex
and organized into hierarchical structures.
This explains why, until recently, 
there were no tools dedicated to this task,
even though such tools have existed for several decades 
for the textual counterparts~\cite{Miller85diff1}.
%Unix \emph{diff} command~\cite{Miller85diff1}.
%
The former tool
ScoreDiff~\cite{Foscarin19dlfm}, % Foscarin19ismir
and its fork MusicDiff~\cite{Martinez25benchmark},
use, in order to perform a comparison,
edit distances calculated from an intermediate
sequential (unstructured ) representation of the score content: 
Music21 streams~\cite{Cuthbert10music21}.
There are two main drawbacks to this approach.
The first is slowness, 
due to the quadratic time complexity of the algorithms computing the (string) edit distance.
The second is that the vocabulary for differences is limited to basic text edit operations:
insert / delete / replace (only insert / delete in~\cite{Martinez25benchmark})
which are not always best suited % informative enough 
for representing differences in musical content. % well suited
%from the fact that they are based on a linear representation of scores,
%which is not appropriate for music scores that are inherently hierarchical and multi-dimensional.

The alternative approach presented here, based on the TSM representation, 
has been applied successfully to some challenging case studies, 
see~\cite{Wang26icccm,Wang26lbd}.

\paragraph{Comparison of two TSM dags.}
We propose a new approach
whose key component is an algorithm for the comparison of TSM dags.
Given two TSM dags representing two monophonic voices with chords, 
it performs a {recursive descent},  
in parallel in the two dags,
stopping as soon as the node labels diverge,
which is identified as a new difference.

\begin{example} \label{ex:diff1}
Figure~\ref{fig:descent} shows the content of two voices in two 3/4 bars, 
that we may see as different versions.
A parallel descent into the left and right versions 
will stop 3 times, once in each beat.
\noindent
In beat~1, the diverging nodes are $\Div_3$ (left) and $\Div_2$ (right), in the second half of the beat, 
and this difference is identified as a rhythm change. % corresponding to a \emph{replace} operation between the two division nodes. 
%The time distance is twice~$\frac{1}{6}$ (8th note) and the surface distance is~1 (deletion of $\FA_5$);
%
\noindent
In beat~2, 
we find a \emph{fragmentation}, in the sense of~\cite{Mongeau90comparison}:
the replacement of a single note $\MI_5$ (left, in a leaf node) by several notes $\Div_2(\MI_5, \RE_5)$ (right), 
at the same time position in the bar, and while preserving the total duration.
\noindent
Finally in beat~3, the pair made of $\Deco$ (left) and $\DO_5$ (right)
%The case 3 could have several interprations. We have chosen to consider it as a 
corresponds to the \emph{deletion} of an ornament, the grace note $\RE_5$.
%In this last case, we continue the recursive descent in the right child $\DO_5$ of $\Deco$ but no other difference is found.
After finding this difference, 
%between the nodes labeled $\Deco$ (on the left) and $\DO_5$ (on the right), 
%which corressponds to the deletion of ornament, 
we continue the recursive descent into
the right child $\DO_5$ of $\Deco$ (left side) 
and the node $\DO_5$ (right side),
but no other difference is found.
\endex
\end{example}

\input{fig-descent}

During this process, it may happen that we visit a pair of nodes, 
respectively in the left and right dags, 
with different associated time intervals, 
because of the presence of shared nodes.
In this case, the procedure continues the descent in the left or right dags asynchronously, 
until it finds a pair of nodes with the same time interval (resynchronization).

Overall, the recursive descent algorithm visits each left and right node at most once,
and therefore has linear time complexity in the worst case,
unlike algorithms for calculating edit distances between strings or between trees~\cite{Hajic16omr}.

Each {difference} identified is characterized by the nodes involved in the TSM dags in comparison,
with, for each dag, 0, 1 or several nodes (in case of asynchrony).
%The last case occurs when meeting shared nodes, for resynchronizing,
%so that every \emph{diff} covers the same time interval in both scores. 
The relevant information that can be reported to the user
includes the labels of these nodes and their corresponding time intervals.
A difference category can be associated with each pair of distinct node labels;
these names do not correspond to fixed editing operations used in the definition of an edit distance,
but can be chosen arbitrarily depending on the use case.

\paragraph{Extension to several voices and bars.}
The algorithm briefly described above
compares two monophonic voices containing chords within one bar.
This is actually the final (recursive) step
in a more general procedure that first proceeds bar by bar, 
aligning identical bars using a
\emph{longest common subsequence} (LCS) algorithm~\cite{Hunt76diff},
then performs a \emph{matching}
of the voices within different bars, using a dedicated algorithm,
before finally calling the parallel recursive descent described above 
for each pair of different voices.

\paragraph{Time and surface distances.}
In addition to the list of detected differences,
the procedure also calculates two distances between the scores.

The \emph{time distance} corresponds to the cumulative duration 
of the time intervals over which the scores diverge.
%calculated based on the temporal alignment of the nodes in %the two dags.
During the recursive parallel descent,
when a pair of nodes with different labels or different time intervals is encountered,
the duration of the intervals involved on both sides is added to the global time distance.

Another distance calculated, called \emph{surface distance}, 
is a symbolic error rate based on notational attributes not related to time.
During the descent, when a difference is found between two nodes,  
this distance is updated with an edit distance between the sequence of attributes not related to time
in the yield leaves under these nodes.

\begin{example}\label{ex:diffdist}
Let us come back to Example~\ref{ex:diff1}
and Figure~\ref{fig:descent}.
The time distance 
associated to the difference found in first beat
is twice~$\frac{1}{6}$ (duration of an eighth note) 
and the surface distance is~1: 
a simple deletion of $\FA_5$, 
obtained by the comparison (Levenshtein edit distance) 
of the sequences of yield leaves: 
$\FA_5, \SOL_5, \LA_5$ (left)
and $\SOL_5, \LA_5$ (right).
It should be noted that, in this comparison of sequences,
we do not take note duration into account
(we consider this issue to have been addressed by temporal distance),
but only their other attributes not related to time.

For the difference found in the second beat,
the time distance is also twice~$\frac{1}{6}$, 
%since the total duration of the notes is preserved,
and the surface distance is~1,
corresponding to the insertion of $\MI_5$ 
obtained by the comparison of the sequences of yield leaves: 
$\MI_5$ on the left
and $\MI_5, \RE_5$ on the right.

In beat 3, 
%after finding the difference between the nodes labeled $\Deco$ (on the left) and $\DO_5$ (on the right), 
the time distance which corresponds to the deletion of the ornament $\RE_5$
is zero, as the duration of this grace note, 
and the edit distance is~1 (one operation of deletion).
The rest of the descent, into $\DO_5$ under $\Deco$ on the left and $\DO_5$ on the right,
does not yield any new difference,
and therefore does not contribute to the time or surface distances.
\endex
\end{example}

The time and surface distances are normalized 
and combined into a similarity measure between two TSM dags representing scores.

\paragraph{Annotation lists.}
%Annotations are compared differently from the rhythmic structure. 
During the parallel recursive descent, 
the lists of annotations of the left and right nodes in comparison are also taken into account.
It is also the case of the lists of floating annotation in two different bars in comparison, 
%(located at time positions), 
as well as the root annotation lists of the two scores.

In order to compare two lists of annotations,
we use a complete ordering on the annotations,
defined as a lexicographic order
based on two components: the annotation category
(articulation, dynamics, etc.) and a hash value % called \emph{subcode}
used to distinguish between two annotations of the same type.
The two lists to be compared are first sorted 
according to the above ordering, 
then compared using the Levenshtein edit distance,
with a cost of 1 for inserting or deleting an annotation
and, for replacing an annotation $a$ with $b$:
0 if $a = b$, 1 if $a$ and $b$ belong to the same category but are different,
and $+\infty$ if $a$ and $b$ belong to different categories.
The edit distance calculated is added to the global surface distance, 
and, moreover, every edit operation induced 
(insertion, deletion or replacement of annotations)
is recorded in the difference list.

\paragraph{Disjoint penalties.}
% clear separation between the time-related aspects and the other aspects of the objects in comparison.
This approach, with two separate distances for aspects respectively related and unrelated to time,
follows a principle of \emph{disjoint penalties}, 
defined in~\cite{McLeodSteedman18MV2H} in the context of music transcription evaluation:
every difference should only be counted once.
This is particularly important when comparing music scores, 
whose elements have several attributes of different nature,
unlike \eg characters in a text file.
%
%In our approach, 
In the parallel descent algorithm,
priority is given to a comparison based on temporal aspects,
namely the comparison of the internal labels (time interval operators) of the nodes,
during a synchronous traversal (relative to the associated time intervals)
of the left and right TSM dags.
That defines the time distance.
The calculation of the surface distance occurs second,
once a difference has been detected between two nodes,
and does not take time-related aspects into account;
these aspects are therefore counted only once
in the global similarity measure.

\paragraph{Canonical form.} \label{sec:NF}
A crucial point for the comparison of music scores is to be able to rely 
on an unambiguous representation of the musical content.
With MusicXML or MEI encodings, the same musical content can be represented in many different ways,
which prevents comparing directly the (text) content of files in such formats in order to compare two digital scores.
With an abstract intermediate representation such as TSM,
it is possible, using an import procedure like the one presented in Section~\ref{sec:import},
to provide a kind of canonical form for a given digital music score
(see \eg the discussion at the end of Example~\ref{ex:shared}).
Consequently, comparing two scores boils down to comparing their canonical forms in TSM,
and the differences identified are real differences, perceptible to a reader of the scores,
rather than differences due to encoding peculiarities.

Furthermore, in the case of scores with different structures
(for instance, \emph{timewise} and \emph{partwise}, 
 see Section~\ref{sec:trs-swap} and Figure~\ref{fig:timewise}),
it is possible to apply a \emph{normalization} procedure,
by mean of a series of transformations on the associated TSM dags,
using rules in Section~\ref{sec:TRS}, 
until structurally equivalent normal forms are obtained,
which can be meaningfully compared.
The types of expected normal forms can be formally defined using
the dag grammars presented in Section~\ref{sec:ta}.
%mode defined by the time signature, 
%Figure~\ref{fig:timesig}, 
%mode change when reading a tuplet...

%%%%%%%%%%%%%%%%%%%%%%%%%%%%%%%%%%%%%%%%%%%%%%%%%%
%% transcription
%%%%%%%%%%%%%%%%%%%%%%%%%%%%%%%%%%%%%%%%%%%%%%%%%%
\subsection{Automated Music Transcription}\label{sec:transcription}
In another application to the MIDI-to-score (M2S) transcription problem, 
we are studying the conversion of MIDI input data into a TSM dag, 
and subsequently into a digital music score in an XML encoding. % format.
To this end, we use weighted tree grammar models and  $k$-best parsing.

We assume first a fixed weighted tree grammar~$\G_0$ calculating, 
for each TSM tree $t$, its cost of readability
in the \emph{minplus} tropical semiring $\Semiring$, see Section~\ref{sec:wta}.
%with operators $\oplus$ and $\otimes$. \florent{semiring}

Next, we build a second weighted tree grammar~$\G_w$
based on the MIDI input, treated as a sequence of events $w$,
which calculates, for each TSM tree $t$,
the cost of aligning the events of $w$
with the basic elements labelling the leaves of~$t$.
This alignement may be compared to quantization with a grid, 
except that here, the durations in the grid are not uniform, %periodic 
but defined hierarchically, 
according to the structure of a tree $t$ (generated by $\G_w$).
The alignement cost may be~$+\infty$ (semiring absorbing element) 
in case of mismatch.
Actually, $\G_w$ does not simply consider single MIDI events in $w$ 
but subsequences, called tokens, that represent score elements
like a note, a rest, a note decorated with an ornament 
or a chord~\cite{Amagasu24tokenization}.
Moreover, the cost of alignment is a pointwise distance, in seconds,
computed (for $t$) using an estimated tempo.

The grammars $\G_0$ and $\G_w$ are combined,
with a construction similar to intersection~\cite{Jacquemard22ciaa},
into a weighted grammar % $\G_0 \otimes \G_w$ 
which calculates the combination,
with operator $+$, %$\otimes$,
of readability and alignement costs.
Finally, a TSM tree with minimal combined cost is computed 
by a $k$-best parsing algorithm %~\cite{Bjorklund22improved-n-best}. %~\cite{Huang05kbest}.
(see paragraph at the end Section~\ref{sec:wta}).
Note that the grammars $\G_0$ and $\G_w$ generate
TSM trees and not dags: 
they only use ties for representing note continuations.
The symbols $\Tie$ generated are furthermore converted, when appropriate,
into shared nodes 
(hence trees are casted into dags, 
 see \eg discussions about Figures~\ref{fig:meter-Gould} and~\ref{fig:meter-trees}
 regarding the relevance of such conversions),
in a subsequent post-processing step involving 
rewriting with the inverse of rule~\eqref{eq:sharedtie} (and other rules).

The above procedure (see Section~\ref{sec:library} about its implantation)
has been applied to different case studies.
In these applications, the weight values in grammar $\G_0$ correspond to preferences
regarding the presence of ornaments, tuplets, \etc.
There are different possible strategies for their choice, 
for instance, they can be learned from a corpus of scores~\cite{Foscarin19learning}.
%It happened actually that more naive manual crafting of weights
%give better transcription results.
Moreover, the construction of $\G_0$ depends on 
a time signature (see Figure~\ref{fig:timesig}).
%\florent{fig. T.S.?}
A simple but effective strategy is to test transcriptions
using several~$\G_0$ grammars corresponding to different time signatures
and to keep the one resulting in a transcription with the lowest cost.

Altogether, the above procedure %implemented in qparse
proposes an efficient approach to M2S transcription
(see also \cite{Foscarin19parse} for a former reference now a bit outdated),
accurate in particular for the processing of complex rhythms, ornaments and rests
(see paragraph below on the latter points).
%balance weight of grammar for such features and...
We will not describe it in more details in this paper,
but will instead focus on illustrating, in this context,
specific uses of certain TSM features presented in the previous sections.

\paragraph{Intermediate non-legit TSM dags.}
Some TSM dags do not directly correspond to a valid musical notation.
This is, of course, undesirable when generating a score from a dag
in the final processing step,
but it can nevertheless be useful during the intermediate steps.
To illustrate this point, 
let us consider two cases of TSM dags
made of a node labeled with $\Deco$ and 
either a left child (ornament) or a right child (decorated event) 
which is a rest.
None of these could be written into a musical score,
but they both correspond to situations frequently encountered
when processing MIDI data:
micro-rests (represented by "grace rests")
or very short notes (represented by a rest with a grace note).

The first case, the \emph{grace rests}, can typically occur
when playing without legato on an electronic keyboard.
One of the challenges in transcription, therefore, is determining
whether these rests should be notated or ignored.
The definition of a global threshold is a common and delicate problem, 
% in MIDI-to-score transcription,  
as it would ignore the context (\eg the surrounding density of notes).
In qparse, our approach consists of delegating to the $k$-best parsing mechanism
the decision of whether a gap in the MIDI input corresponds to a true rest or a grace rest,
in a manner similar to how the distinction between notes and grace notes is handled 
(but with different weights in the initial grammar $\G_0$).
In the final score, genuine rests are notated, %actual
and grace rests are simply ignored,
but they can serve as feedback to the user.

The second case, an ornamental grace note decorating a rest, 
could in fact correspond to a note played very briefly,
whose actual duration (sustain) during performance
is much shorter than the duration indicated in the score.
Our approach is a post-processing, by rewriting this pattern  
into a note with a particular articulation, 
with a rule of the form:
\begin{equation}
\Deco(x, \Rest) \to \dot{x}
\label{eq:staccato}
\end{equation}
where $x$ is a $\Note$ or $\Chord$ and $\dot{x}$ is the same element
with an additional \emph{staccato} or \emph{staccatissimo} articulation.  
Similar other rules are used for post-treatment of play without legato, 
such as 
the rule \eqref{trs:staccato} in Example~\ref{ex:staccato},
Section~\ref{sec:srs}.

\paragraph{Voice Separation.} %\input{fig-drums-voicesep}
Let us focus now on another use of TSM dag rewriting in M2S transcription.
The above procedure based on $k$-best parsing has been applied to 
the transcription of monophonic sequences.
When the input sequence embeds several voices in a single MIDI track,  
a voice separation step is required, 
which, roughly, amounts to decide, 
for each two MIDI notes sounding simultaneously, 
whether they belong to the same chord or to two different voices.
This difficult task depends on rhythm quantization,
since the notion of simultaneity refers to quantized events.
% which is a well-known problem 
% in music information retrieval~\cite{Fujishima99, Raphael01, Raphael02, Raphael03, Raphael04, Raphael05, Raphael06}}
We have explored two different approaches for combining the two tasks
of voice separation and rhythm quantization.

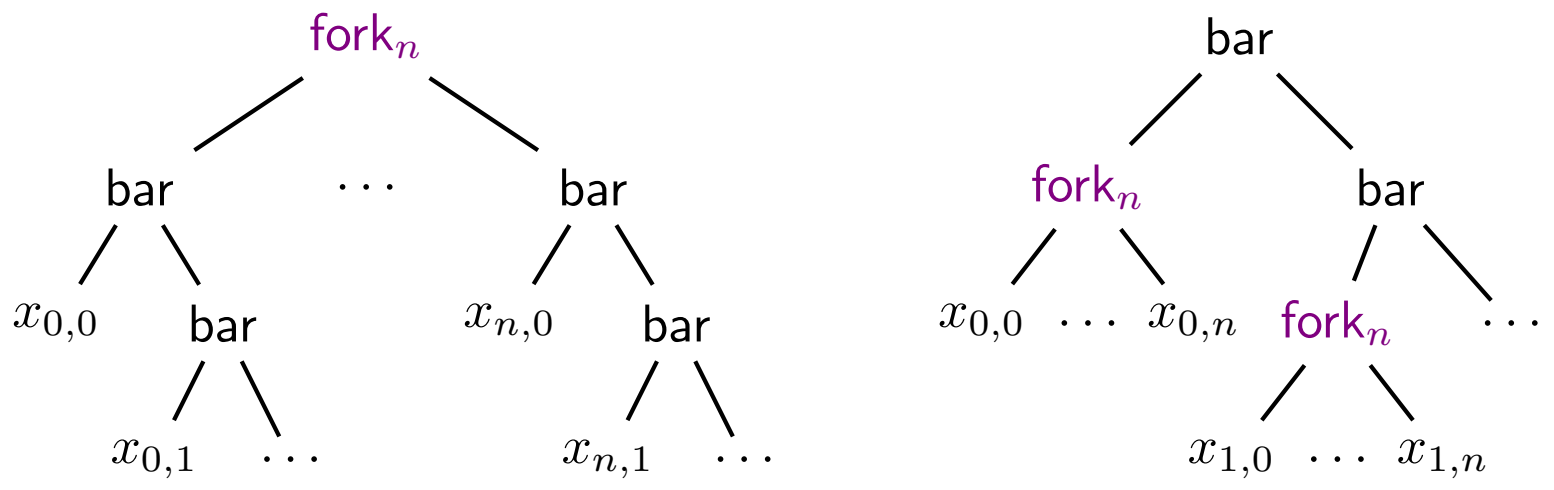
\begin{figure}
\begin{center}
\begin{tabular}{ccc}
\begin{tikzpicture} [baseline,-,thick]
\tikzstyle{level 1}=[level distance=10mm,sibling distance=15mm]
\tikzstyle{level 2}=[level distance=9mm,sibling distance=11mm]
\tikzstyle{level 3}=[level distance=9mm,sibling distance=9mm]
\node {$\color{violet}\Fork_n$} 
	child { node {$\Bar$} 
		child { node {$x_{0, 0}$}} % \color{blue}
		child { node {$\Bar$} 
			child { node {$x_{0,1}$}}
			child { node {$\ldots$}} } }
	child { node {$\ldots$} edge from parent [draw=none] }
	child { node {$\Bar$} 
		child { node {$x_{n,0}$}} % \color{red}
		child { node {$\Bar$} 
			child { node {$x_{n, 1}$}}
			child { node {$\ldots$}} } };
\end{tikzpicture}
& &
\begin{tikzpicture} [baseline,-,thick]
\tikzstyle{level 1}=[level distance=10mm,sibling distance=20mm]
\tikzstyle{level 2}=[level distance=9mm,sibling distance=7mm]
\tikzstyle{level 3}=[level distance=9mm,sibling distance=7mm]
\node {$\Bar$} 
	child { node {$\color{violet}\Fork_n$} 
		child { node {$x_{0, 0}$}} % \color{blue}
		child { node {$\ldots$} edge from parent [draw=none] }
		child { node {$x_{0,n}$}} } % \color{red}
	child { node {$\Bar$}
		child { node {$\color{violet}\Fork_n$} 
			child { node {$x_{1, 0}$}} % \color{blue}
			child { node {$\ldots$} edge from parent [draw=none] }
			child { node {$x_{1, n}$}} } % \color{red}
		child[sibling distance=16mm] { node {$\ldots$} } };
\end{tikzpicture}
\end{tabular}
\end{center}
\caption{Partwise and Timewise representations, 
             where $x_{b, v}$ represents the content of bar number $b$, for voice number $v$.}
\label{fig:partwise}\label{fig:timewise}
\end{figure}

In the context of M2S piano transcription, 
we are exploring a top-down approach 
where voice separation is performed upstream, 
on (unquantized) MIDI input, 
using symbolic constraint solving techniques~\cite{Amagasu24Master}.
The result of the voice separation procedure is a set of $n$ monophonic MIDI tracks than may contain chords.
Then, for all $1 \leq i \leq n$, 
the $i$th track is converted separately into a TSM tree $t_i$ 
that contains no $\Fork$ symbol (but contains $\Bar$ symbols).
The $n$ tree obtained are reconciliated into a single TSM tree
in a \emph{partwise} form: $\Fork(t_1,\ldots, t_n)$. 
This tree, is then converted into \emph{timewise} form by 
iterated application of the rule \eqref{eq:forkbar}
(see Figure~\ref{fig:timewise}).

% !TEX root = TSM.tex

An alternative approach %that we are considering 
to M2S transcription works bottom-up.
All the MIDI data are quantized by $k$-best parsing, all voices simultaneously.
The result is a big TSM tree, with lots of $\Tie$'s, 
similar to the tree at the end of Example~\ref{ex:chordification}, Section~\ref{sec:chordification}.
That tree describes a ranking of score elements %transcribing the MIDI input
into slices, ordered by onset time, 
% a sequence of pseudo-chords with inner $\Fork$
also called \emph{contigs}, see Section~\ref{sec:chordification}. %in the literature~\cite{Chew04voicesep,Guiomard16contigs}).
The elements in each contig are then organized into chords and voices, using $\Chord$ and $\Fork$ symbols,
during a voice separation step.
The $\Fork$ symbols are furthermore propagated upwards, 
using the inverse of the transformation procedure presented 
in Section~\ref{sec:chordification}. %Example~\ref{ex:chordification}

This approach has been applied successfully to the transcription 
of electronic drumkits~\cite{Digard22worms,Digard22dlfm,Jacquemard25mecdrums}.
In this settings, voice separation only depends on the MIDI number 
of each MIDI event (which is mapped to a drumkit element).
Voice separation (in contigs) is much more complex for the piano.
An algorithm was developed by
Lydia Rodriguez-De la Nava as part of her doctoral dissertation~\cite{Rodriguez25phd},
drawing in particular on principles proposed by David Huron~\cite{Huron01voice}.
It is yet to be integrated in the above transcription procedure.

%%%%%%%%%%%%%%%%%%%%%%%%%%%%%%%%%%%%%%%%%%%%%%%%%%
%% Library
%%%%%%%%%%%%%%%%%%%%%%%%%%%%%%%%%%%%%%%%%%%%%%%%%%

\section{TSM Library}\label{sec:implantation}\label{sec:lib}\label{sec:library}
%\florent{TBC. $\to$ CL?  (short)}
The TSM representation  % defined in Section
has been implemented as a \textsf{C++}20 library.
A Python binding was written by Lydia Rodriguez-De la Nava~\cite{Rodriguez25phd}.
This library includes an API for stack-based construction of a TSM dag, 
functionalities for dag traversal (with a {Visitor Pattern}),
as well as the application of the transformation rules of Section~\ref{sec:rewriting}, with strategies.
During the construction of a TSM dag with the API, 
a structure similar to the piano-roll semantics of Section~\ref{sec:piano-roll}, called \emph{index}, 
is built automatically.
It is used internally for simplifying some accesses to TSM dags, 
and can also be navigated through the API.

%\paragraph{Import.}\label{sec:import}
The procedure importing a TSM dag from a given score file,
described in Section~\ref{sec:import},
has been implanted in Python, on the top of the TSM library, 
and using the Music~21 toolkit~\cite{Cuthbert10music21} for parsing scores in XML formats.

%\paragraph{Export.}
The TSM library can also export a TSM dag into 
a score in the XML encoding of the Music Encoding Initiative (MEI, \cite{MEI}) 
or in pdf.
This export facility has been written using the 
library libMEI included in the Verovio project~\cite{Pugin14Verovio}.

The transcription procedure described in section~\ref{sec:transcription},
based on the construction of TSM dags using weighted tree grammars and a $k$-best parsing procedure, 
has been implemented in a separate library called qparse
% on the top of the TSM library
which is also written in~C++ for the sake of efficiency.

The diff procedure presented in Section~\ref{sec:diff}
has also been implemented in~C++. 
This code is currently included in the TSM library.

%%%%%%%%%%%%%%%%%%%%%%%%%%%%%%%%%%%%%%%%%%%%%%%%%%
%% conclusion
%%%%%%%%%%%%%%%%%%%%%%%%%%%%%%%%%%%%%%%%%%%%%%%%%%

\section{Conclusion}
% !TEX root = TSM.tex
This paper proposes a new hierarchical model of music notation, 
following other tree-structured representations~\cite{Laurson09PWGL,Agon02RRR,Rohrmeier20rhythm}. 
Its main originalities are
a strictly structural encoding of all data related with time,
without digital values or symbols, 
a flexible representation of polyphony
%the essential component of music that is 
%(time-points and onsets and durations),
%with a finite set of labels enabling 
and the application of techniques 
issued from the theories of tree and graph rewriting, 
formal languages and parsing, and tree and graph metrics.
%and applications to the problems of music score comparison and music transcription.

% - constraint solving, quality assessment and correction
% - complexity metrics
% - analysis structured as trees
% - representation of time

\medskip %\noindent
Constraining the content of a musical score to fit into a structure 
similar to a syntax tree is, in particular, a way to 
automatically ensures that this content complies with certain syntactic constraints.
For example, as noticed in Introduction, 
the content of a bar represented as a TSM dag will
necessarily have a duration that corresponds exactly to one bar, 
whereas, with representations in the form of sequences of symbols,
such a duration constraint must be verified with an external mechanism~\cite{Leo25tenor}.
The dag and tree grammars of Section~\ref{sec:language} can be used to
express, and verify, other \emph{type constraints} 
related to compliance with musical notation rules,
whether these are strictly mandatory rules, notational conventions,
or preferences intended to improve the readability of scores~\cite{Gould11Notation}
(see the examples in Figures~\ref{fig:meter-Gould} and~\ref{fig:meter-trees}).
These constraints can be qualitative, with the models of Section~\ref{sec:ta}, 
or quantitative, with those of Section~\ref{sec:wta}.
Such an approach could prove usefulness in evaluating the quality of digital music scores,
to identify errors but also to suggest corrections~\cite{Leo26PhD}.
In this context,
quantitative approaches based on formal languages,
such as \emph{$k$-best parsing} algorithms,
could be considered for enumerating correction suggestions,
ranked according to certain criteria.
%...generate suggestion of modification of a score to ensure such rules...
%
The problem of \emph{typechecking}, mentioned in Section~\ref{sec:ta}, 
\ie the verification that a transformation is well typed, 
could also be worth studying for proving properties 
of transformations of Section~\ref{sec:rewriting}.
%...in particular representation of set of descendants
%Also when some normal form is expected, see discussion at the end of Section~\ref{sec:diff}.
%- rewriting *** unification / disunification (wrt equations)...
%other application of grammar languages...
%interesting for conformance testing, 
%in complement or rewrite rules

\medskip %\noindent
The TSM diff approach presented in section~\ref{sec:diff}
could find applications in problems such as
version management for digital musical scores,
\eg in the context of corpus construction~\cite{Hentschel25corpus}
\florent{git of scores}
or for the evaluation of transcription or optical music recognition (OMR) tools,
or, more generally, systems that generate music scores.
The similarity distance, defined for the purpose of comparing music scores,
presented in this section is an example of a metric that can be calculated directly on TSM dag structures.
We are interested in developing other metrics based on this representation,
in particular some complexity metrics related to the difficulty of reading or interpreting a score.
%based on tree metrics or tree edition...
For instance, descriptors such as the size of a dag, its depth, its tree-width,
or the number of nodes with multiple incoming edges (shared nodes),
could prove relevant as indicators 
for evaluating the rhythmic difficulty of a score
\cite{Pressing02complexity,Thul08rhythm,Despax26phd}.

\medskip %\noindent
Some approaches in computational musicology represent
the results of analyses as trees in order to model hierarchical groupings,
similar to syntactic parse trees in computational linguistics~\cite{LerdahlJackendoff83GTTM,Rizo19MEI}.
In this context, formal generative grammars
can be used to parse sequences of chords or notes into syntax trees
\cite{Rohrmeier11jmm,Harasim20treebank} --
in a way, our approach to transcription follows a similar idea.
%In some branches of music analysis, the results of analysis are represented using trees
%(\eg time span tree of~\cite{LerdahlJackendoff83GTTM}, 
%harmonic tree~\cite{Rohrmeier20rhythm}).\cite{Rizo19MEI}.
%Roughly, in these approaches analysis = parsing 
%of unstructured (sequential) data into a hierarchy
%
%
TSM is currently restricted strictly to the representation of music scores, 
and does not support tree-structured representation of analyses.
%it is limited when it comes to applications in automated music analysis, 
%compared \eg to \cite{Rohrmeir}
We could consider extending the model into this direction,
for example with the integration of an analysis 
into the structure of a TSM dag representing the analyzed partition,
as an annotation.
One challenge in this context would be to integrate 
some of the TSM dag processing methods described above
(transformation by rewriting, recognition by grammars or automata)
into parsing-based musicological analysis processes.
We could also study the integration of TSM and its advanced representation of rhythmic notation 
into other analysis frameworks with more sophisticated representation of 
harmony, texture or instrumentation~\cite{Rohrmeier20rhythm,RomeroGarcia24AST}.

%*** serialization could be included in TSM lib 
%for converting a TSM dag into a sequence of tokens...
%ML procedures eq for transcription Beyer, LeoPhd

% \medskip %\noindent
% \florent{remove?}
% Most of the time,  in computer science disciplines, 
% quantitative and continuous representation of time as real values of seconds are used\cite{timedautomata}.
% ... alternative representation also exist in CS, 
% such as discrete, clock-based~\cite{synchronousprogramming} periodic,
% or qualitative, temporal logics...
% We are however not aware of the use of tree or dag structured time representations in these disciplines.
% %Although tree structures are ubiquitous in CS
% %(to give just one example, the equation and rules in Section~\ref{sec:transformations}
% % come the theory term rewriting~\cite{DershowitzJouannaud90}).
% It might be interesting to compare a hierarchical model model of time 
% such as the one presented in this paper
% \florent{open problem}
% with other representations of temporal data used in the context
% of fields related to the processing of data with a temporal dimension
% and related to human activities, such as speech or health data.
% %
% \florent{NLP / speech processing, health data (Chew)}

%%%%%%%%%%%%%%%%%%%%%%%%%%%%%%%%%%%%%%%%%%%%%%%%%%
%% Biblio
%%%%%%%%%%%%%%%%%%%%%%%%%%%%%%%%%%%%%%%%%%%%%%%%%%

% For bibtex users:
%\usepackage{cite}
\bibliographystyle{abbrv} % 
\bibliography{references}

\end{document}